%% file: main.tex
\documentclass[10pt,twocolumn,letterpaper]{article}

\usepackage{cvpr}              % To produce the CAMERA-READY version
\input{preamble}

\usepackage{multirow}

\definecolor{cvprblue}{rgb}{0.21,0.49,0.74}
\usepackage[breaklinks,colorlinks,allcolors=cvprblue]{hyperref}

\def\confName{CVPR}
\def\confYear{2027}

\title{\ourmodel: Dense Reward Prediction with Spatio-Temporal Reasoning}

\author{
Paul Pacaud$^{1}$ \quad Moritz B\"ohle$^{2}$ \quad Juliette Marrie$^{2}$ \quad Javier A. L. Gonzalez$^{1}$\\
Cordelia Schmid$^{1}$ \quad Shizhe Chen$^{1}$\\[0.5em]
$^{1}$Inria, \'Ecole normale sup\'erieure, CNRS, PSL Research University \qquad $^{2}$Kyutai\\
{\tt\small https://www.di.ens.fr/willow/research/roboprogress/}
}

\begin{document}
\twocolumn[{%
\renewcommand\twocolumn[1][]{#1}%
\maketitle
\input{figs/teaser}
\vspace{1em}
}]
\input{sec/0_abstract}    
\input{sec/1_intro}

\input{sec/2_related_work}

\input{sec/3_method}

\input{sec/4_dataset}
\input{sec/5_expr}

\input{sec/6_conclusion}
{
    \small
    \bibliographystyle{ieeenat_fullname}
    \bibliography{main}
}

\input{sec/supplementary/X_suppl}

\end{document}

%% file: preamble.tex
\usepackage{colortbl}
\usepackage{xspace}
\newcommand{\ourmodel}{RoboProgress\xspace}
\newcommand{\ourdata}{RoboProgBench\xspace}

\usepackage{pifont}

%% file: figs/teaser.tex
\begin{center}
    \centering
    \includegraphics[width=\textwidth]{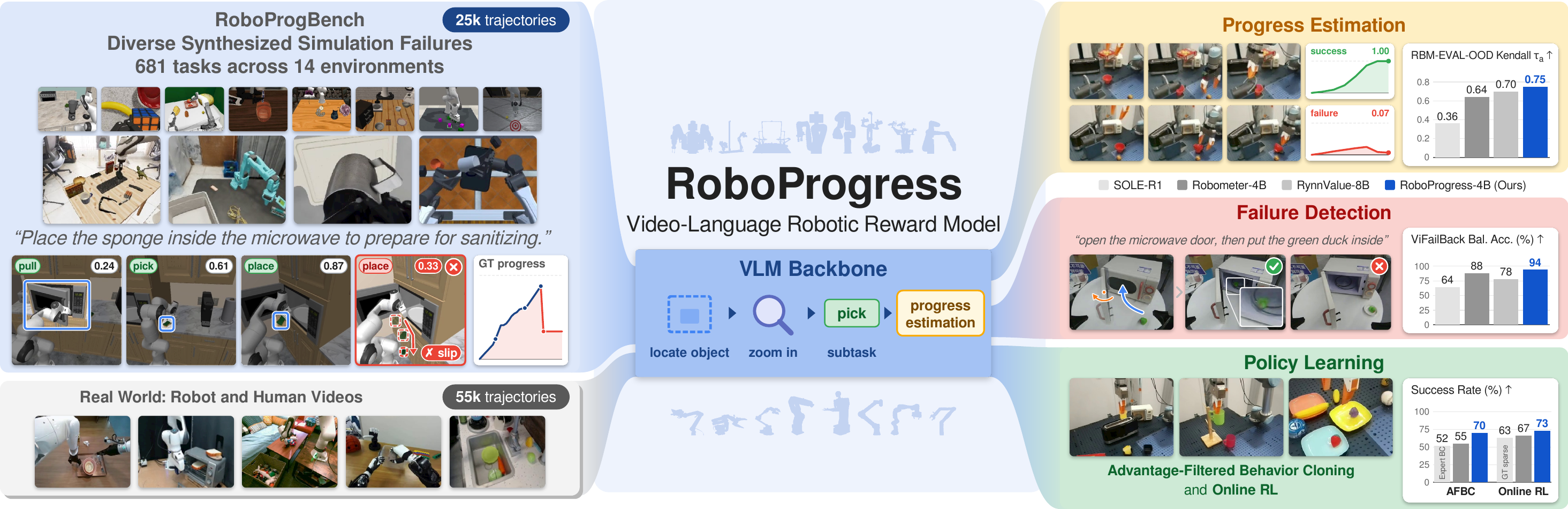}
    \captionof{figure}{\textbf{Task progress is not monotonic: reward models should capture setbacks.} We synthesize RoboProgBench with dense progress and grounding labels on successes and failures (left). RoboProgress grounds each frame in object and subtask before estimating progress (center), achieving state-of-the-art results on progress estimation, failure detection, and supporting policy learning (right).
    }
    \label{fig:teaser}
\end{center}%

%% file: sec/0_abstract.tex
\begin{abstract}

Robotic reward models provide fine-grained feedback for policy learning by estimating task progress from visual observations.
However, existing training datasets contain limited failure examples, often labeled only by their final outcomes rather than when execution goes wrong. Moreover, reward models can overlook subtle but task-critical object-state differences in complex scenes, confusing successful subtask completion with incomplete or failed execution.
To address these limitations, we introduce \ourmodel, a vision-language robot reward model with coarse-to-fine visual grounding. It first localizes the relevant objects and zooms in to capture their fine-grained states while retaining scene context, then identifies the current subtask; together, these grounded cues drive frame-level progress estimation.
To support training and evaluation, we introduce \ourdata, a benchmark with dense progress, subtask, and object annotations across simulated and real-world trajectories. Its training split contains 80k trajectories, combining real-world demonstrations with simulation data generated by a new automatic framework capturing diverse failures. Its evaluation split comprises 1k manually annotated out-of-distribution trajectories and introduces progress transition accuracy to assess whether predicted progress correctly captures changes in task advancement.
\ourmodel achieves state-of-the-art performance on out-of-distribution progress estimation and failure detection benchmarks, while improving online reinforcement learning and data filtering for policy learning in simulation and on real robots. Project webpage available at \href{https://www.di.ens.fr/willow/research/roboprogress/}{\textit{https://www.di.ens.fr/willow/research/roboprogress/}}.

\end{abstract}

%% file: sec/1_intro.tex
\section{Introduction}
\label{sec:intro}

\input{figs/roboprogress_architecture}

Learning reliable robotic manipulation policies requires scalable ways to measure task execution.
Automatic reward models can guide policy optimization in reinforcement learning (RL)~\cite{tang2025deeprlrobots,tian2026positionreward}, support demonstration selection for behavior cloning (BC)~\cite{li2025roboticil}, or enable runtime execution monitoring~\cite{agia2024sentinel}.
Compared with sparse success rewards~\cite{shan2026rd}, dense rewards, such as frame-level task progress~\cite{ma2025gvl,liang2026robometer}, provide more informative feedback especially for long-horizon manipulation tasks.
However, manually designing dense rewards requires task-specific expertise and is difficult to scale across diverse tasks.

To alleviate manual reward engineering, prior work has explored reward learning from demonstrations~\cite{ng2000algorithms,abbeel2004apprenticeship,ziebart2008maximum,finn2016guided,chen2021learning,kumar2023graph}.
Recent approaches improve generalization using large vision-language models (VLMs)~\cite{radford2021clip,bai2025qwen3vl,comanici2025gemini}.
Some query pretrained VLMs in a zero-shot or in-context manner~\cite{ma2025gvl}; some train task- or language-conditioned reward models on top of pretrained vision-language features~\cite{zhang2025rewind,chen2025sarm,gu2026safe}; and others finetune VLMs with frame-level progress supervision or pairwise ranking signals~\cite{liang2026robometer,tan2025robodopamine}.

Despite these advances, reliable progress estimation remains challenging, as it requires recognizing subtle visual differences that determine whether a subtask has actually been completed.
A successful grasp and a missed grasp may produce similar full scene observations, differing only in a small region around the object and gripper.
Reward models can overlook these local details, confusing incomplete or failed execution with successful subtask completion.

Limitations in existing training data further constrain reward model learning.
Although recent reward models use more than a million training videos~\cite{liang2026robometer,huang2026rynnvalue}, successful demonstrations dominate, while failure trajectories are limited and often annotated only with final binary labels.
Such labels do not reveal when execution goes wrong or how much progress is lost.
To compensate, prior work synthesizes failures artificially, \eg, by temporally rewinding successful videos or pairing them with mismatched instructions~\cite{zhang2025rewind,liang2026robometer}.
However, such edits only manipulate existing footage and do not produce new physical events such as slips or missed grasps.
These limitations affect not only training but also evaluation: predictions that simply increase over time can score well without tracking setbacks.
Reliable evaluation therefore requires dense progress annotations for both successful and failed trajectories to assess whether models capture advancement or regressions.

In this work, we introduce \emph{\ourmodel}, a VLM-based reward model with coarse-to-fine visual grounding.
The model first localizes task-relevant objects, then zooms in on localized regions to examine fine-grained object states, and identifies the current subtask.
By combining this focused view with the broader scene context, \ourmodel connects local evidence of subtask completion to frame-level task progress.
For training and evaluation, we construct \emph{\ourdata}, a benchmark with dense progress, subtask, and object annotations.
Our automatic framework generates diverse failures in simulation through perturbations of expert trajectories such as slips, imprecise grasps, and incorrect placements, and labels per-frame progress, subtask segments, and task-relevant object boxes in both simulated and real-world trajectories.
The resulting training split contains 80k trajectories: about 25k simulated trajectories spanning 681 tasks in 14 environments, and about 55k real-world robot and human videos from public datasets.
The evaluation split comprises 1k manually annotated, out-of-distribution trajectories covering successful, suboptimal, and failed executions, supporting evaluation of progress prediction and grounding.
We further introduce \emph{progress transition accuracy} to measure agreement between predicted and annotated progress transitions across successful and failed executions.

Our contributions are as follows:
\parskip=0.1em
\begin{itemize}[itemsep=0.1em,parsep=0em,topsep=0em,partopsep=0em,leftmargin=1.5em]
    \item We propose \ourmodel, a VLM-based reward model that combines object localization, visual zooming, and subtask recognition to estimate progress from fine-grained object states and scene context.

 \item We introduce \ourdata, a benchmark with dense progress, subtask, and object annotations for successful and failed trajectories. It contains 80k automatically annotated training trajectories, combining real-world demonstrations with simulated failures, and 1k manually annotated out-of-distribution evaluation trajectories. We further propose progress transition accuracy, a metric evaluating per-step progress.

    % \item \ourmodel achieves state-of-the-art progress estimation and failure detection, and improves policy learning through online RL and data filtering in simulation and on real robots.
    \item \ourmodel achieves state-of-the-art out-of-distribution progress estimation and zero-shot failure detection, and improves policy learning through online RL in simulation and data filtering on real robots.
\end{itemize}
We will release datasets, code, and models.

%% file: figs/roboprogress_architecture.tex
\begin{figure*}[t]
    \centering
    \includegraphics[width=0.9\linewidth]{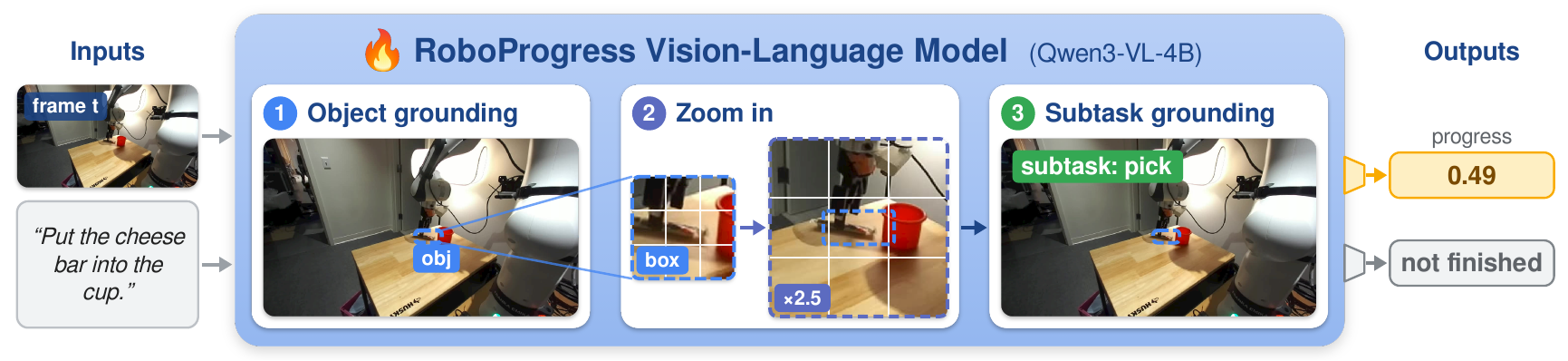}
    \caption{\textbf{Overview of RoboProgress.}
    Given a video and task instruction, the VLM performs three steps per frame: (1)~\emph{object grounding} predicts the task-relevant box; (2)~\emph{zoom-in} encodes the box crop and its $2.5\times$ enlargement into $3{\times}3$ region tokens each; and (3)~\emph{subtask grounding} identifies the ongoing subtask. These grounded predictions guide frame-level progress and task-completion estimation.
    % Given a video and task instruction, the VLM grounds its prediction in three steps, repeated for every frame. (1)~\emph{Object grounding}: it predicts the box of the task-relevant object. (2)~\emph{Zoom in}: the box and a $2.5\times$ enlarged crop around it are each re-encoded as $3{\times}3$ region tokens, giving the model a close-up of the object and of its surroundings. (3)~\emph{Subtask grounding}: it names the ongoing subtask. Conditioned on these grounded predictions, the model outputs a dense progress value and whether the task is finished.
    }
    \label{fig:roboprogress_architecture}
    \vspace{-1.3em}
\end{figure*}

%% file: sec/2_related_work.tex
\section{Related Work}
\label{sec:related}

\noindent\textbf{Reward Modeling for Robotic Manipulation.}
Reward design remains a critical challenge for robotic manipulation~\cite{christiano2017deep}. 
To reduce the substantial effort required for hand-crafted reward engineering, classical reward learning methods infer reward functions from expert demonstrations~\citep{ng2000algorithms,abbeel2004apprenticeship,ziebart2008maximum,finn2016guided,ho2016gail,fu2018learning,mu2024drs}. 
Preference-based reward learning relaxes the need for absolute reward annotations by learning from comparisons between trajectories~\citep{christiano2017deep}. 
These approaches establish important foundations for reward learning, but often remain tied to tasks seen during training.
Our work focuses on dense progress estimation that generalizes across manipulation tasks.
% Although these methods provide an important foundation, they often remain tied to tasks and environments seen during training, limiting their use as general-purpose supervision. 
% In this work, we pursue a more generalizable robotic reward model that estimates dense task progress across diverse manipulation tasks.

\noindent \textbf{Vision-Language Models for Robot Reward Modeling.}
The scaling of multi-modal foundation models has catalyzed a shift toward using VLMs~\cite{radford2021clip,bai2025qwen3vl,comanici2025gemini} in robotic reward modeling. 
Early work explores VLMs in a zero-shot manner for predicting rewards and values~\citep{ma2025gvl,sontakke2023roboclip,rocamonde2023vlmrm}, using vision-text embedding similarity or VQA-style assessment. 
TOPReward~\citep{chen2026topreward} derives rewards directly from VLM token probabilities conditioned on observations and task descriptions.
Since manipulation tasks are inherently structured, recent methods leverage VLMs to generate explicit task-relevant structures for reward computation~\cite{patel2025iker,zhao2025training,lee2025kagi,mandikal2026sparta,guzey2025hudor,shi2025p2r,memmel2026closing} such as keypoint-based reward code~\cite{patel2025iker}, waypoint trajectories with distance-based shaping rewards~\cite{lee2025kagi}, or temporal stage transitions~\citep{hung2025victor}.
While these approaches provide dense and interpretable reward signals, they rely heavily on pretrained VLMs that are not tailored to robotic interaction, require multiple components in the pipeline, and are often limited to rigid object manipulation. 
Some works use VLMs to annotate progress labels for reward learning~\citep{wang2024rlvlmf,ghosh2025prefvlm,zhang2024grape,ye2023rlfp}, then train lightweight reward functions on the resulting supervision. 
To more fully exploit pretrained vision-language representations, recent frameworks instead finetune VLMs as robotic progress or success predictors~\citep{liang2026robometer,zhang2025rewind,chen2025sarm,tan2025robodopamine,xu2026robodopamine20historyconditionedoodaware,lee2026roboreward,zhai2025vlac,ma2023liv,fu2024furl,du2023success,luo2024robot_success,alakuijala2025vlc,kim2025reds,procvlm2026,yzhang2026progresslm}. 
These models are trained on large-scale robot trajectories, human-object interaction videos, or trajectory-comparison datasets. 
ReWiND~\citep{zhang2025rewind} constructs failures from 
rewound trajectories and semantically mismatched video-language pairs, while Robometer~\citep{liang2026robometer} scales trajectory-level reward learning by ranking concatenated trajectory pairs. 
Such learned rewards are increasingly used in online RL and VLA self-improvement pipelines~\citep{wu2026lrm,lu2025vlarl,physicalintelligence2025pi06,ghasemipour2025selfimproving}.
Despite this progress, many VLM-based reward models regress scalar scores directly from pixels and language, overlooking spatial and temporal structures for progress. We address this with a grounding-before-prediction framework. 
% In robotics, prior work has incorporated spatial grounding to localize task-relevant objects and interactions for policy planning or action prediction~\citep{yuan2024robopoint,zhou2025roborefer,huang2025roboground,tu2026sgvla,zhang2026from,chen2025gondola}.  To our knowledge, RoboProgress is the first robotic reward model that explicitly trains spatial and temporal grounding for dense progress estimation.

\noindent\textbf{Robot Reward Datasets.} Large-scale robot datasets \cite{khazatsky2024droid,open_x_embodiment_rt_x_2023} primarily contain successful demonstrations, while available failure data often provide only outcome-level labels \cite{lee2026roboreward}, supporting binary success prediction \cite{gu2026safe} or preference ranking \cite{liang2026robometer} rather than dense progress supervision. Human annotations~\cite{zhai2026helphumanefficientlargescalerobot} can provide dense labels but are costly to scale. To reduce annotation effort, ReWiND \cite{zhang2025rewind} synthesizes decreasing progress through temporal reversal, while RoboReward \cite{lee2026roboreward} constructs counterfactual and temporally clipped examples, without generating new physical events.
% Guardian \cite{pacaud2025guardian} instead synthesizes physical execution failures in RLBench, but remains limited to failure detection and relies on a single simulation environment.
Guardian \cite{pacaud2027guardian} instead synthesizes physical execution failures in RLBench, but remains limited to failure detection and a single simulation environment.
SOLE-R1 \cite{schroeder2026soler1} generates simulated failures, but only from random noise injection in RoboCasa. In contrast, our RoboProgBench automatically synthesizes physically executed failures across 681 tasks and 14 simulation environments, providing dense progress labels that explicitly capture setbacks. 
It also incorporates existing spatial and temporal annotations~\cite{li2026robointer} and extends them through an automatic grounding pipeline to annotate subtasks and task-relevant object boxes.
% Beyond progress supervision, some datasets provide spatial and temporal grounding annotations \cite{li2026robointer} but not paired with dense failure labels. RoboProgBench jointly annotates frame-level progress, subtasks, and objects.

%% file: sec/3_method.tex
\section{The Proposed Model: \ourmodel}
\label{sec:method}

Our goal is to estimate dense task progress from visual observations and a language instruction.
Given temporally ordered RGB frames $o_{1:T}$ and an instruction $\ell$, \ourmodel predicts frame-level progress $\hat p_t\in[0,1]$, where $1$ denotes task completion.
The model combines object localization, object zoom-in with multi-scale region encoding, and subtask grounding to assess fine-grained object states in their task context before progress estimation (\Cref{fig:roboprogress_architecture}).

\subsection{Model Architecture}
\label{sec:method_architecture}

\begin{figure}
    \centering
    \includegraphics[width=1\linewidth]{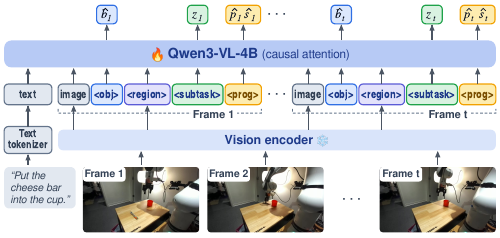}
    \caption{\textbf{\ourmodel architecture.} The VLM applies causal attention over the instruction, visual history, and grounding tokens. For each frame $t$, it predicts the object box $\hat{b}_t$ from $\langle\text{obj}\rangle_t$; the frozen vision encoder then encodes crops around $\hat{b}_t$ into the $\langle\text{region}\rangle_t$ tokens; finally, the VLM predicts the subtask embedding $z_t$ from $\langle\text{subtask}\rangle_t$, and the progress $\hat{p}_t$ and task-completion logit $\hat{s}_t$ from $\langle\text{prog}\rangle_t$.}
    \label{fig:model_arch}
    \vspace{-1em}
\end{figure}

\ourmodel converts a pretrained VLM into a dense robotic reward model by adding special tokens and lightweight prediction heads, as illustrated in~\Cref{fig:model_arch}.
% The VLM encodes the language instruction $\ell$ and each RGB frame $o_t$ using its textual and visual encoders, respectively.
% The resulting tokens are serialized into a single causal sequence, with each frame accompanied by tokens for object localization, region encoding, subtask grounding, and progress prediction:
The instruction $\ell$ and each RGB frame $o_t$ are embedded as text and visual tokens and interleaved into a single causal sequence in which each frame is followed by object localization, region, subtask grounding, and progress tokens:
\begin{equation}
    \ell, %\quad
    \big[
        o_t,\,
        \langle\mathrm{obj}\rangle_t,\,
        \langle\mathrm{region}\rangle_t,\,
        \langle\mathrm{subtask}\rangle_t,\,
        \langle\mathrm{prog}\rangle_t
    \big]_{t=1}^{T},
\end{equation}
where $\langle\mathrm{region}\rangle_t$ denotes a block of visual region tokens.

\noindent\textbf{Spatial grounding.}
For each frame $t$, an MLP predicts the normalized object box $\hat b_t\in[0,1]^4$ from the final hidden state of $\langle\mathrm{obj}\rangle_t$.
The predicted box guides multi-scale region encoding: a tight crop captures fine-grained object details, while an expanded crop preserves surrounding interaction context.
% Both crops are encoded by the frozen visual encoder and spatially average-pooled into $3 \times 3$ token grids, yielding 18 region tokens per frame.
% We add region type and box coordinate embeddings to these region tokens.
Both crops are encoded by the frozen visual encoder and spatially average-pooled into $3 \times 3$ grids.
This yields 18 region tokens per frame, to which we add region type and box coordinate embeddings.
These representations provide a close-up view of objects for progress predictions.

\noindent\textbf{Subtask grounding.}
The current subtask provides a temporal reference for interpreting object states.
We project the hidden state at $\langle\mathrm{subtask}\rangle_t$ into the semantic space of a frozen text encoder, producing a normalized embedding $z_t$.
Training aligns $z_t$ with the text embedding of the annotated subtask primitive. The subtask token provides a representation of the execution stage for progress estimation.

\noindent\textbf{Progress and success prediction.}
The final token $\langle\mathrm{prog}\rangle_t$ aggregates the instruction, visual history, and spatio-temporal grounding representations under causal attention.
Following prior work~\cite{liang2026robometer,bellemare2017distributionalperspectivereinforcementlearning,farebrother2024stopregressingtrainingvalue}, we formulate progress estimation as distributional classification.
The hidden state at $\langle\mathrm{prog}\rangle_t$ predicts a categorical distribution $\pi_t$ over $K=10$ uniformly spaced centers $c_k\in[0,1]$.
This formulation supports soft supervision while recovering continuous progress estimates through the expectation $\hat p_t=\sum_{k=1}^{K}c_k\pi_{t,k}$.
A separate head predicts a binary task completion logit $\hat s_t$.

\subsection{Training Objectives}
\label{sec:method_objectives}

We train \ourmodel with two types of supervision: progress losses and grounding losses.

\noindent\textbf{Progress supervision.}
We train progress prediction as classification with soft ground-truth targets.
For each annotated progress value $p_t$, we distribute the target probability mass between its two neighboring bin centers, yielding $q_t \in[0,1]^K$.
The progress and success losses are
\begin{equation}
\begin{aligned}
    \mathcal L_{\mathrm{prog}}
    &= \mathbb E_t\!\left[\mathrm{CE}(q_t,\pi_t)\right],\\
    \mathcal L_{\mathrm{succ}}
    &= \mathrm{BalancedBCE}(s,\hat s),
\end{aligned}
\end{equation}
where $s$ and $\hat s$ are the ground-truth labels and corresponding logits.
Each loss uses only examples with the relevant supervision; the construction of progress and completion labels is described in \Cref{sec:dataset}.

\noindent\textbf{Grounding supervision.}
Object localization combines coordinate regression and generalized intersection-over-union~\cite{rezatofighi2019generalizedintersectionunionmetric,carion2020detr}.
Given the predicted and ground-truth normalized object boxes $\hat b_t,b_t\in[0,1]^4$, the loss is:
\begin{equation}
    \mathcal L_{\mathrm{obj}}
    = \mathbb E_t\!\left[
        \alpha_{l_1}\|\hat b_t-b_t\|_1
        +\alpha_{g}\big(1-\mathrm{GIoU}(\hat b_t,b_t)\big)
    \right].
\end{equation}
For subtask grounding, let $e_t^+$ be the normalized text embedding of the target description and $\mathcal E$ the set of candidate subtask text embeddings used for contrastive training.
We align the predicted embedding with its target using
\begin{equation}
    \mathcal L_{\mathrm{sub}}
    =-\mathbb E_t\!\left[
        \log
        \frac{\exp(z_t^\top e_t^+/\tau)}
        {\sum_{e\in\mathcal E}\exp(z_t^\top e/\tau)}
    \right],
\end{equation}
where $\tau$ is the temperature.
Both losses are averaged over frames with the corresponding annotations.

% Following DETR~\cite{carion2020detr}, we set $\alpha_{\mathrm{L1}}=5$ and $\alpha_{\mathrm{GIoU}}=2$.

% \noindent\textbf{Auxiliary region supervision.}
% \sz{Check if we really need it or we could remove.}
% The region tokens show content that the progress token can also reach through the visual tokens of the full frame, so the model can learn to ignore them. To make them informative, we apply the progress head to the mean hidden state $\bar h^r_t$ of the region tokens of frame $t$ and train its logits $\hat{\pi}^{r}_t$ with the same target as the progress token:
% \begin{equation}
%     \mathcal{L}_{\mathrm{reg}}
%     =
%     \mathbb{E}_{t\in\mathcal{T}_{\mathrm{prog}}}
%     \left[
%     \mathrm{CE}\!\left(
%     \mathrm{Project}(p_t),
%     \hat{\pi}^{r}_t
%     \right)
%     \right].
% \end{equation}
% This readout is only used in training; at inference, progress is read from $\langle\mathrm{prog}\rangle_t$. The spatial grounding loss combines both terms:
% \begin{equation}
%     \mathcal{L}_{\mathrm{spatial}}
%     =
%     \mathcal{L}_{\mathrm{obj}}
%     +
%     \mathcal{L}_{\mathrm{reg}},
% \end{equation}

\noindent\textbf{Training strategies.}
We train \ourmodel in two stages.
The first stage trains object localization from full-frame observations without region features.
The second stage incorporates multi-scale region features derived from the model's predicted boxes.
Gradients do not propagate through the box-to-crop operation.
Each training clip contains $T=8$ frames.
% Unlike uniform sampling~\cite{liang2026robometer}, we retain the first trajectory frame and randomly select seven additional frames, preserving their temporal order.
Unlike uniform sampling~\cite{liang2026robometer}, we retain the first trajectory frame and randomly select the other seven, kept in temporal order.
This exposes the model to varying temporal intervals and clips ending at different stages of execution.

At inference, we sample frames uniformly and use the model’s predicted object boxes to extract multi-scale region features before each progress prediction.

% For temporal grounding, we supervise the predicted subtask embedding using a set of 9 predefined primitive skills from RoboInter~\cite{li2026robointer}, which are more accurately annotated than noisy subtask descriptions.

%% file: sec/4_dataset.tex
\input{figs/dataset_overview_sim}

\section{\ourdata Benchmark}
\label{sec:dataset}

Training \ourmodel requires dense progress and grounding supervision across both successful and failed executions.
Existing datasets do not jointly provide these annotations: successful demonstrations often lack grounding labels, while failures are scarce and typically carry only trajectory-level binary labels.
We therefore synthesize failures with dense progress labels in simulation (\Cref{sec:dataset_failure_generation}), automatically annotate simulated and real-world trajectories with grounding labels (\Cref{sec:dataset_grounding}), and introduce a high-quality evaluation benchmark to evaluate progress prediction on unseen real-robot executions (\Cref{sec:dataset_ood}).

\subsection{Automated Failure Data Generation}
\label{sec:dataset_failure_generation}

Starting from expert demonstrations in existing simulation benchmarks, our framework generates failed executions through event-triggered perturbations and assigns dense progress labels to all generated trajectories (\Cref{fig:dataset_overview}).

\noindent\textbf{Replay verification.}
We replay the recorded actions of each expert demonstration from its initial state and retain it only if the success check passes in the simulator.
The verified replay provides a successful execution and a reference for generating failures.

\noindent\textbf{Failure generation via perturbation.}
We inject a perturbation at a manipulation event, \eg, grasp, transport, or placement, detected from the simulator state.
We implement five failure modes across simulators:
\emph{slip} opens the gripper during transport;
\emph{imprecise grasp/push/pull} offsets the approach so that contact misses the target object;
\emph{wrong placement} redirects placement to an incorrect location;
\emph{wrong state} interrupts a state-changing action (\eg, closing a door) before the target state is reached;
and \emph{wrong object} redirects manipulation to a distractor.
For each successful trajectory, we randomly sample a failure mode.
We discard near misses in which the object lands very close to its correct position, as such rollouts are visually ambiguous.

\noindent\textbf{Dense progress annotation.}
Progress labels are computed from the subtask timeline of the task and from the verified events.
For a task with $S$ subtasks, let $k_t$ denote the number of completed subtasks and $f_t \in [0,1]$ the partial progress within the current subtask.
Frame-level progress is $p_t = \frac{k_t + f_t}{S}$, with $p_t=1$ upon task completion.
For the reaching and transport subtasks, partial progress is determined by the reduction in end-effector-to-object and object-to-goal distances, respectively, and decreases as the corresponding distance increases.
For other subtasks, progress is interpolated linearly between their verified start and end events.
Once a simulator event confirms the failure, progress decreases linearly from the perturbation onset to that event, down to the value at the last subtask boundary whose outcome still holds and stays constant if nothing is undone.

\noindent\textbf{Summary.}
Our simulated training set contains about 25k trajectories (12.6k successful replays and 12.4k failures) from 14 environments, spanning 681 tasks and 8 robots.
Failures comprise slips (36.7\%), imprecise grasps/pushes/pulls (30.1\%), wrong placements (17.7\%), wrong states (8.0\%), and wrong objects (7.5\%).
We combine these with about 55k trajectories from public real-world datasets, including robot demonstrations and human videos, covering about 9.4k distinct instructions.
These sources contain 47.6k successful and 7.7k failed trajectories; the failures provide only trajectory-level binary labels.
Detailed simulated and real-world sources are listed in the supplementary material.

\subsection{Grounding Annotation}
\label{sec:dataset_grounding}

We now describe the annotation pipeline that generates subtask segments and relevant object boxes.

\noindent\textbf{Subtask annotation.}
We use existing subtask annotations whenever available, including those released with simulation benchmarks~\cite{robocasa365,liu2023libero} and provided by RoboInter~\cite{li2026robointer} for DROID~\cite{khazatsky2024droid} and RH20T~\cite{fang2024rh20t}.
% For simulation, we use the released subtask annotations from the benchmarks when available. For real-world, we leverage RoboInter~\cite{li2026robointer} that annotates DROID~\cite{khazatsky2024droid} and RH20T~\cite{fang2024rh20t} trajectories.
When annotations are not available, we automatically derive them from the robot's proprioception. A rule-based parser turns the instruction into an ordered chain of atomic actions with
their objects; \eg, ``Open the drawer and place the battery in the drawer'' becomes
\emph{approach the drawer} $\rightarrow$ \emph{grasp the drawer} $\rightarrow$
\emph{open the drawer} $\rightarrow$ \emph{approach the battery} $\rightarrow$
\emph{grasp the battery} $\rightarrow$ \emph{place the battery in the drawer}.
This sequence specifies the expected grasp-and-release cycles (two in this example), which we compare with those detected from the gripper states.
If they match, the detected cycles determine action segments; otherwise, we discard the inferred labels.
When object states are available, we identify the object manipulated in each cycle to resolve ordering ambiguities in instructions such as ``put the banana and the apple in the bowl.''
Each subtask is assigned a language description and an action primitive.
In this way, we efficiently generate subtask annotations at scale.

\noindent\textbf{Object box annotation.} For simulation, object boxes are rendered from the simulator's segmentation masks for each camera and frame, together with one gripper box per arm.
The box always follows the object \emph{intended} by the instruction, even when a wrong-object failure manipulates a distractor. For real-world data, DROID~\cite{khazatsky2024droid} and RH20T~\cite{fang2024rh20t} come with object boxes from RoboInter~\cite{li2026robointer}. For the other real-world datasets, we annotate the successful episodes automatically.
First, Qwen3-32B~\cite{yang2025qwen3technicalreport} extracts the manipulated object from the instruction, SAM~3.1~\cite{carion2025sam3segmentconcepts} tracks it through the video, and RobotSeg~\cite{Mei_2026_CVPR_RobotSeg} tracks the gripper.
% Among candidate object instances, we keep the one closest to the gripper, and discard object labels that never touch the gripper or never move.
We then keep the candidate instance closest to the gripper, and discard labels of objects that never touch it or never move.

\noindent\textbf{Annotation quality audit.} We manually audit 200 trajectories sampled across task types and datasets. Automatic annotations achieve 95.5\% frame-level subtask accuracy and 96.0\% object identification accuracy. Object boxes achieve 0.89 mean IoU with manually annotated references.

\subsection{Evaluation Dataset and Metrics}
\label{sec:dataset_ood}

\noindent\textbf{Evaluation dataset.}
Existing reward benchmarks contain only sparse outcome labels, which do not test whether a model detects \emph{when} progress is lost.
We therefore introduce \ourdata-OOD, an out-of-distribution (OOD) benchmark of 1,094 trajectories (598 successful, 141 suboptimal, 355 failed).
It contains 1,004 real trajectories across 10 tasks, recorded on SO-100 and UR5 arms with human teleoperation and rollouts of $\pi_0$~\cite{black2024pi_0}, $\pi_{0.5}$~\cite{intelligence2025pi05}, X-VLA~\cite{zheng2025xvla}, REKI~\cite{marrie2026reki} and Cosmos Policy~\cite{kim2026cosmos}, and 90 trajectories over 7 tasks from REALM~\cite{sedlacek2025realm}, a simulator held out from training.
For each trajectory, the full progress, object boxes, and subtasks are labeled by human annotators.

\noindent\textbf{Evaluation metrics.}
We evaluate progress estimation with three metrics.
\emph{(i) Kendall's $\tau_a$} is the rank correlation between the progress predicted at the last frame and the trajectory quality, averaged over tasks. For each task, we have successful, suboptimal, and failed trajectories.
\emph{(ii) Value-Order Correlation} (VOC)~\cite{ma2025gvl} measures the Pearson correlation between predicted progress and time.
This metric assumes that progress increases over time and therefore does not account for progress loss during failed executions.
We extend it to VOC$^{*}$ by computing the correlation separately on segments with increasing and decreasing ground-truth progress, negating the correlation for decreasing segments, and averaging the scores equally across the two segment types.
Thus, VOC$^{*}$ rewards predictions that follow the annotated direction of progress.

While $\tau_a$ evaluates only the final frame and VOC$^{*}$ captures overall trends within segments, neither directly measures the accuracy of individual progress transitions.
We therefore introduce \emph{(iii) Progress Transition Accuracy} (PTA), which evaluates whether predicted progress changes between consecutive frames have the correct sign.
PTA is the mean of the accuracy for ground-truth increases and the accuracy for ground-truth decreases.
By weighting increases and decreases equally, it measures sensitivity to both task advancement and progress loss.
Both VOC$^{*}$ and PTA use the dense progress annotations of successes and failures in \ourdata-OOD.

% \emph{(ii) Value-Order Correlation} (VOC)~\cite{ma2025gvl} is the Spearman correlation between predicted progress and time, computed on the segments where the ground-truth progress increases.
% On RoboProgBench, where progress also decreases, we report VOC$^{*}$, which rewards predictions that rise with time on the increasing segments and fall with time on the decreasing ones, averaged over both segment types.
% Both metrics have blind spots: $\tau_a$ only reads the last frame, and a predictor that increases linearly with time obtains a perfect VOC.
% We therefore introduce \emph{(iii) Progress Transition Accuracy} (PTA), the balanced accuracy of the predicted direction of progress over transitions between consecutive frames:
% \begin{equation}
% \text{PTA} = \tfrac{1}{2}\left(\text{Recall}^{+} + \text{Recall}^{-}\right),
% \end{equation}
% where Recall$^{+}$ and Recall$^{-}$ are the fractions of increasing and decreasing ground-truth transitions predicted with the correct sign.
% PTA evaluates the sign of the progress difference, the signal used downstream as a dense reward or an advantage, and requires dense progress labels.

%% file: figs/dataset_overview_sim.tex
\begin{figure*}[t]
    \centering
    \includegraphics[width=\textwidth]{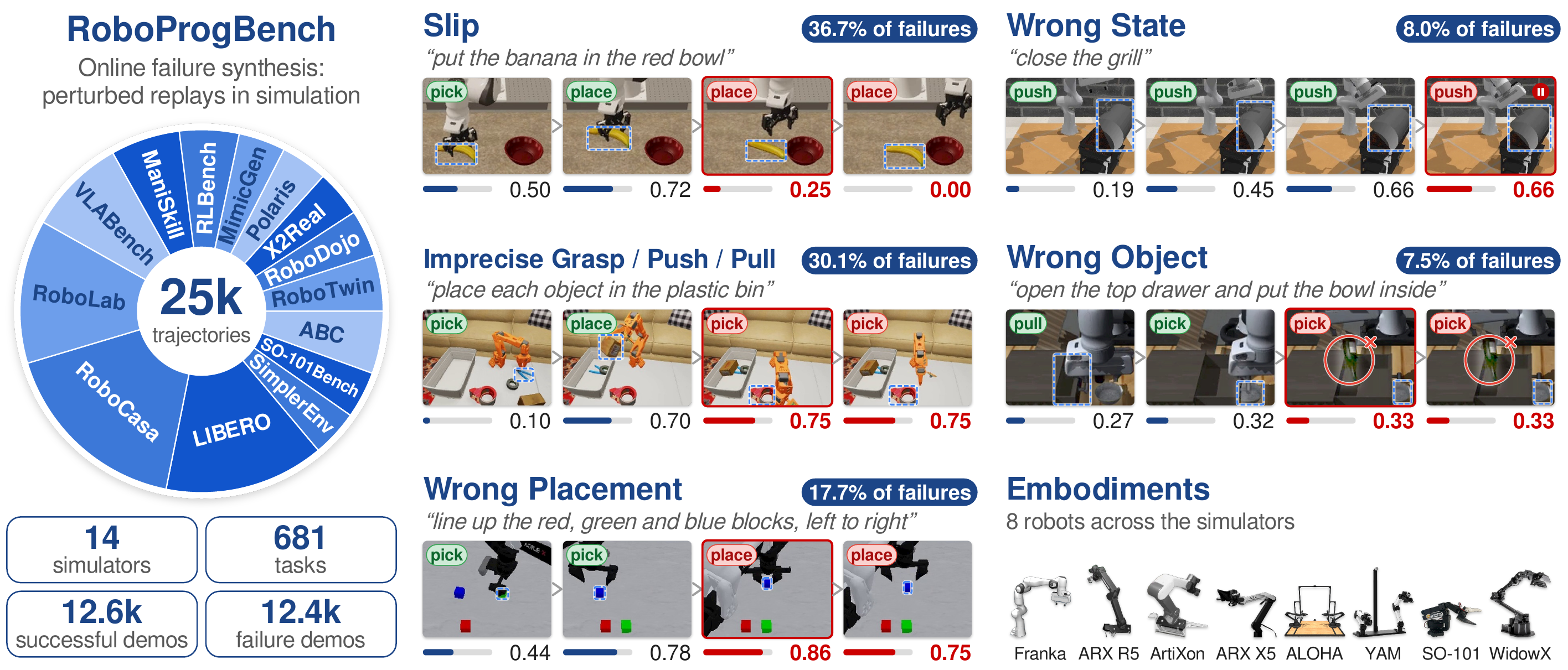}
    \caption{\textbf{Failure Data Generation Framework.} We synthesize failures online in simulation across 14 environments and 681 tasks (left). For each successful demonstration, we replay it and inject a perturbation that produces one of five failure modes (right), and we annotate every frame with its progress, current primitive and manipulated object.
    }
    \label{fig:dataset_overview}
\end{figure*}

%% file: sec/5_expr.tex
\section{Experiments}
\label{sec:result}

\subsection{Implementation Details}
We train \ourmodel on the 80k trajectories of RoboProgBench, with Qwen3-VL-4B-Instruct~\cite{bai2025qwen3vl} as the VLM backbone. 
For subtask grounding, we use a closed vocabulary of 9 action primitives, encoded with a frozen MiniLM~\cite{wang2020minilmdeepselfattentiondistillation} text encoder. For spatial grounding, each crop is resized to $192\times192$ pixels before encoding, and the context crop enlarges the predicted box by $2.5\times$. 
Real successes use a linear progress target ~\cite{liang2026robometer}; real failures supervise only completion. Following prior work~\cite{zhang2025rewind,liang2026robometer,lee2026roboreward}, we also augment each successful real clip with a synthetic failure in the data sampler, either a rewind, an instruction mismatch, or an early truncation.
We freeze the visual encoder and fine-tune the LLM, the special token embeddings and the prediction heads, each a two-layer MLP.
We use AdamW~\cite{loshchilov2019decoupledweightdecayregularization} with a learning rate of $2\times10^{-5}$ and a batch size of 64. Training takes 1,500 steps, around 6 hours on 2 H100 GPUs. More details are provided in the supplementary material.

\subsection{Ablation Studies}

\input{tables/eval_ablations}
\input{tables/eval_OOD_progress}
\input{tables/eval_failure_detection}

\Cref{tab:ablations} evaluates on \ourdata-OOD the cumulative contributions of simulated training data, random frame sampling, and grounding components, starting from Qwen3-VL-4B~\cite{bai2025qwen3vl} trained only on the real-world data.

\noindent\textbf{Training data.}
Adding simulated trajectories from \ourdata improves all three metrics, with particularly large gains in VOC$^{*}$ (+0.31) and PTA (+0.15).
Our generated failures capture manipulation errors such as slips and missed grasps, with dense labels indicating when and how much progress is lost.
These gains highlight the value of failure trajectories with dense progress supervision for learning temporal progress changes.

% \textbf{Training data.}
% Adding the simulated trajectories of RoboProgBench to the real-world ones improves $\tau_a$ from $0.60$ to $0.66$, as the simulated failures provide dense supervision of decreasing progress.

\noindent\textbf{Frame sampling.}
Random frame sampling further improves $\tau_a$ from $0.70$ to $0.76$.
During training, we retain the first frame and randomly sample the remaining frames in temporal order, exposing the model to clips with varying endpoints and temporal spacing.
The last sampled frame can therefore depict any stage of execution, reducing the opportunity to associate the end of an input clip with task completion.
Hence, the gains are most pronounced in final-frame quality ranking reflected in $\tau_a$.

% \textbf{Temporal sampling.}
% Random temporal sampling during training further improves $\tau_a$ to $0.72$: clips that end at any stage of the task prevent the model from associating the last frame with completion.

\noindent\textbf{Subtask grounding.}
Adding subtask supervision improves VOC$^{*}$ by 4 points and PTA by 3 points, with a smaller gain in $\tau_a$ ($0.76$ to $0.77$).
The results suggest that the current subtask prediction can encourage the model to distinguish manipulation phases and thus improve progress estimation.

\noindent\textbf{Object grounding and zoom-in.}
Object grounding through box prediction improves $\tau_a$ from $0.77$ to $0.79$, with gains in VOC$^{*}$ and PTA.
Many task-relevant objects are small, and their details may remain difficult to resolve from the full-frame features used for progress estimation.
Zooming into the predicted boxes with multi-scale region encoding provides finer visual detail for assessing object interactions.
This further improves $\tau_a$ to $0.81$, VOC$^{*}$ to $0.58$, and PTA to $0.78$, achieving the best results across all three metrics.
These gains highlight the benefit of incorporating localized visual features beyond box supervision alone.

\noindent\textbf{Grounding quality.}
We evaluate the grounding heads of \ourmodel against the human annotations in \ourdata-OOD.
For subtask grounding, the model predicts the correct action primitive on 83.8\% of frames.
Of the remaining errors, 38\% occur at subtask boundaries, where the predicted transition is one frame early or late.
For spatial grounding, predicted object boxes achieve an IoU above 0 on 89.2\% of frames and above 0.5 on 46.3\%. 
The manipulated objects are small, covering 1.1\% of the image on average, so most errors are boxes that land on the object but are not tight around it.
For region encoding, we enlarge the predicted boxes by $2.5\times$; the resulting crops fully contain the annotated object boxes on 90.0\% of frames.
This indicates that the crops usually retain the complete target object despite imperfect box prediction.

% \textbf{Grounding.}
% Subtask grounding helps to localize failure events, improving VOC$^{*}$ from $0.50$ to $0.54$ and PTA from $0.73$ to $0.76$.
% Box prediction alone slightly improves VOC$^{*}$ ($0.56$) and PTA ($0.77$) but not $\tau_a$: localizing the object is not sufficient if progress is still read from the full-frame tokens.
% Adding region encoding, which feeds the close-up view of the predicted box back to the model, gives the best results and improves $\tau_a$ from $0.73$ to $0.78$.

% \noindent\textbf{Grounding quality.}
% We evaluate the grounding heads of RoboProgress on the human-annotated spatio-temporal labels of RoboProgBench-Unseen. For temporal
% grounding, the subtask head predicts the correct action primitive on 83.8\% of frames. Of the remaining errors, 38\% fall on the frame of a subtask transition, where the model switches primitive one frame too early or too late. For spatial grounding, the predicted object box overlaps the annotated box on 89.2\% of frames (Det@0) and reaches an IoU above 0.5 on 46.3\% of frames (Det@0.5).
% The manipulated objects are small, covering 1.1\% of the image on average, so most errors are boxes that land on the object but are not tight around it.
% The $2.5\times$ enlarged view compensates for this: it overlaps the annotated object on 96.0\% of frames and contains it entirely on 90.0\%.

\subsection{Comparison with State of the Art}

We compare \ourmodel with existing reward models on out-of-domain progress estimation, zero-shot failure detection, and their application for online RL and data filtering in imitation learning.

\input{figs/eval_onlineRL_LIBERO}

\noindent\textbf{Out-of-Domain Progress Estimation.}
We evaluate on RBM-EVAL-OOD~\cite{liang2026robometer}, ManiRewardBench~\cite{chen2026topreward}, and \ourdata-OOD (\Cref{sec:dataset_ood}).
We report $\tau_a$ on all three benchmarks, VOC on the first two, and VOC$^{*}$ and PTA on \ourdata-OOD, as prior benchmarks do not contain dense progress annotations.
As shown in \Cref{tab:sota_ood_reward_eval}, \ourmodel achieves the best results across all reported metrics while using 12--20$\times$ fewer training videos than Robometer~\cite{liang2026robometer} and RynnValue~\cite{huang2026rynnvalue}.
Evaluating progress loss reveals differences that standard VOC does not capture: Robometer and NimCritic achieve VOC scores of $0.95$ and $0.93$ on RBM-EVAL-OOD, but VOC$^{*}$ scores of only $0.31$ and $0.08$ on \ourdata-OOD.
In comparison, \ourmodel performs well in both trajectory-quality ranking and dense progress tracking.

% We evaluate on RBM-EVAL-OOD~\cite{liang2026robometer}, ManiRewardBench~\cite{chen2026topreward} and our RoboProgBench (\cref{sec:dataset_ood}).
% We report $\tau_a$, VOC, VOC$^{*}$ and PTA, defined in \cref{sec:dataset_ood}: VOC on the first two benchmarks, which do not annotate decreasing progress, and VOC$^{*}$ and PTA on RoboProgBench.

% \cref{tab:sota_ood_reward_eval} shows that \ourmodel{} obtains the best $\tau_a$, VOC, VOC$^{*}$ and PTA on the three benchmarks with 12--16$\times$ fewer training videos than Robometer and RynnValue.
% Existing benchmarks do not separate models that track progress from models whose prediction simply increases with time.
% Robometer and NimCritic reach a VOC of $0.95$ and $0.93$ on RBM-EVAL-OOD, but drop to a VOC$^{*}$ of $0.31$ and $0.08$ on RoboProgBench: their predictions continue to rise even when the execution regresses.
% SOLE-R1 shows the opposite profile. It follows the direction of progress within a trajectory, with the second-best VOC$^{*}$ and PTA, but its final prediction does not rank trajectories by outcome ($\tau_a$ of at most $0.42$ across the three benchmarks).
% \ourmodel{} is the only model that is strong on both aspects, with the best $\tau_a$ on all three benchmarks ($0.75$, $0.79$ and $0.81$) and the best PTA ($0.78$): its progress follows the execution frame by frame and its final value reflects the outcome.

\noindent\textbf{Zero-shot Failure Detection.}
We evaluate on the real-world split of RoboFAC~\cite{ye2025robofac} and on ViFailBack~\cite{zeng2025diagnose}, reporting balanced accuracy and F1 with success as the positive class.
An execution is classified as successful if its terminal progress is above $0.9$ and its success probability exceeds $0.5$.
As shown in \Cref{tab:failure_detection}, \ourmodel achieves balanced accuracies of $0.90$ and $0.94$, respectively, exceeding the strongest baselines by 9 and 6 points.
This indicates that our model distinguishes well successful executions from failures.

% We evaluate on the real-world split of RoboFAC~\cite{ye2025robofac} and on ViFailBack~\cite{zeng2025diagnose}.
% An execution is classified as successful when the progress predicted at the last frame is at least $0.9$ and the success probability exceeds $0.5$.
% We report balanced accuracy, precision and recall, with success as the positive class.

% In \cref{tab:failure_detection}, \ourmodel{} improves the best balanced accuracy from $0.81$ to $0.90$ on RoboFAC and from $0.88$ to $0.94$ on ViFailBack.
% SOLE-R1, Robo-Dopamine and RynnValue reject most successes (low recall), whereas Guardian~\cite{pacaud2027guardian}, a VLM trained for failure detection, accepts many failures (lowest precision).
% \ourmodel{} combines high recall and high precision.

\noindent\textbf{Online Reinforcement Learning.}
We evaluate whether the progress predictions of \ourmodel provide useful rewards for online policy improvement on LIBERO~\cite{liu2023libero}, comparing with state-of-the-art method Robometer~\cite{liang2026robometer}.
Since both reward models were trained with LIBERO data, we randomly select 10 tasks excluded from both model trainings.
The base policy is $\pi_0$~\cite{black2024pi_0}, trained on LIBERO-4-suites and further fine-tuned on one demonstration per evaluation task for warm start.
We use DSRL~\cite{wagenmaker2025steering} with predicted progress as the dense reward.
Each task is trained for 100k environment steps across 10 seeds, with evaluation over 50 episodes per task and seed.

\Cref{fig:eval_onlineRL_LIBERO} presents the results.
Starting from an initial success rate of 37.0\%, training with \ourmodel rewards reaches 73.2\%, an improvement of 36.2 points, and outperforms Robometer rewards by 6.7 points.
Both dense rewards also surpass the ground-truth sparse reward (63.1\%).

\noindent\textbf{Advantage-Filtered Behavior Cloning in Real World.}
As online RL is impractical on a real robot, we instead evaluate \ourmodel by using it to select demonstrations for imitation learning.
We use three real-world tasks with a UR5 arm and start from 150 expert demonstrations (50 per task) and a pool of 150 real policy rollouts (55 successes and 95 failures).
Each reward model labels every rollout with dense progress $p_t$. For the action chunk starting at frame $t$, we compute the advantage $A_t = p_{t+50} - p_t$ and keep the chunk when $A_t$ is positive and in the top 35\% of its task.
We train $\pi_{0.5}$~\cite{intelligence2025pi05} on the expert demonstrations plus the filtered chunks, and compare against Robometer~\cite{liang2026robometer} labels and expert-only BC.
Each policy is evaluated over 20 episodes per task with randomized object placements.

As shown in Figure~\ref{fig:eval_afbc_real_robot_SR}, \ourmodel labels reach 70\% average success, compared with 55\% for Robometer and 52\% for expert-only BC.
About two-thirds of the kept chunks come from failed rollouts: dense progress keeps the segments of a failure where the robot still made progress, which whole-trajectory success labels would discard.

\input{figs/eval_afbc_real_robot_SR}

%% file: tables/eval_ablations.tex
\begin{table}[t]
\centering
\small
\setlength{\tabcolsep}{4pt}
\caption{\textbf{Component ablations.}
Each row adds one component to the preceding configuration.
The final row is the full \ourmodel.
All metrics are reported on \ourdata-OOD.
}
\label{tab:ablations}
\begin{tabular}{@{}lccc@{}}
\toprule
Configuration
& $\tau_a \uparrow$
& VOC$^{*} \uparrow$
& PTA $\uparrow$ \\
\midrule
Real data only
& $0.65{\scriptstyle\pm0.03}$
& $0.17{\scriptstyle\pm0.02}$
& $0.58{\scriptstyle\pm0.01}$ \\
\quad + Simulated data
& $0.70{\scriptstyle\pm0.00}$
& $0.48{\scriptstyle\pm0.02}$
& $0.73{\scriptstyle\pm0.01}$ \\
\quad+ Frame sampling
& $0.76{\scriptstyle\pm0.01}$
& $0.50{\scriptstyle\pm0.02}$
& $0.73{\scriptstyle\pm0.01}$ \\
\quad + Subtask grounding
& $0.77{\scriptstyle\pm0.02}$
& $0.54{\scriptstyle\pm0.01}$
& $0.76{\scriptstyle\pm0.01}$ \\
\quad + Object grounding
& $0.79{\scriptstyle\pm0.02}$
& $0.55{\scriptstyle\pm0.01}$
& $0.77{\scriptstyle\pm0.00}$ \\
\quad + Region zoom-in
& $\mathbf{0.81}{\scriptstyle\pm0.02}$
& $\mathbf{0.58}{\scriptstyle\pm0.01}$
& $\mathbf{0.78}{\scriptstyle\pm0.00}$ \\
\bottomrule
\end{tabular}
\vspace{-1em}
\end{table}

%% file: tables/eval_OOD_progress.tex
\begin{table*}[t]
\centering
\caption{\textbf{Out-of-domain progress estimation.} We report $\tau_a$ and VOC on RBM-EVAL-OOD and ManiRewardBench, alongside $\tau_a$, VOC$^*$ and PTA on RoboProgBench-OOD. Mean $\pm$ std over three training runs; best in \textbf{bold}, second-best \underline{underlined}. RoboProgress achieves state-of-the-art results with 12--20$\times$ fewer training videos than Robometer~\cite{liang2026robometer} and RynnValue~\cite{huang2026rynnvalue}.
}
\label{tab:sota_ood_reward_eval}
\setlength{\tabcolsep}{3pt}
\resizebox{\textwidth}{!}{%
\begin{tabular}{lll cc cc ccc}
\toprule
 &  &  & \multicolumn{2}{c}{RBM-EVAL-OOD~\cite{liang2026robometer}} & \multicolumn{2}{c}{ManiRewardBench~\cite{chen2026topreward}} & \multicolumn{3}{c}{RoboProgBench-OOD} \\
 &  &  & \multicolumn{2}{c}{(\#trajs=571)} & \multicolumn{2}{c}{(\#trajs=653)} & \multicolumn{3}{c}{(\#trajs=1,094)} \\
\cmidrule(lr){4-5} \cmidrule(lr){6-7} \cmidrule(lr){8-10}
Model & Backbone & \multirow[b]{-3}{*}{\begin{tabular}[b]{@{}c@{}}Training\\videos\end{tabular}} & $\tau_a$ $\uparrow$ & VOC $\uparrow$ & $\tau_a$ $\uparrow$ & VOC $\uparrow$ & $\tau_a$ $\uparrow$ & VOC$^{*}$ $\uparrow$ & PTA $\uparrow$ \\
\midrule
VLAC~\cite{zhai2025vlac} & InternVL2-8B & ? & 0.17 & 0.69 & 0.13 & 0.58 & 0.27 & 0.24 & 0.42 \\
TOPReward~\cite{chen2026topreward} & Qwen3-VL-4B & -- & 0.17 & 0.58 & 0.61 & 0.62 & 0.34 & 0.13 & 0.49 \\
NimCritic-5B~\cite{xu2026nimcritic} & Wan2.2-TI2V-5B & 253K & 0.32 & 0.93 & -0.15 & 0.89 & 0.17 & 0.08 & 0.54 \\
GVL~\cite{ma2025gvl} & Opus 5 & -- & 0.33 & 0.82 & 0.42 & 0.81 & 0.42 & 0.43 & 0.68 \\
SOLE-R1~\cite{schroeder2026soler1} & Qwen3-VL-8B & 41K & 0.36 & 0.92 & 0.36 & 0.82 & 0.42 & \underline{0.57} & \underline{0.75} \\
RoboReward-8B~\cite{lee2026roboreward} & Qwen3-VL-8B & 45K & 0.47 & 0.90 & 0.53 & 0.86 & 0.47 & 0.29 & 0.38 \\
Robo-Dopamine-2.0-8B~\cite{xu2026robodopamine20historyconditionedoodaware} & Qwen3-VL-8B & 100K+ & 0.45 & 0.79 & 0.51 & 0.85 & 0.66 & 0.42 & 0.60 \\
Robometer-4B~\cite{liang2026robometer} & Qwen3-VL-4B & 1M+ & 0.64 & \underline{0.95} & \underline{0.64} & \underline{0.91} & \underline{0.67} & 0.31 & 0.65 \\
RynnValue-4B~\cite{huang2026rynnvalue} & Qwen3-VL-4B & 1.6M+ & 0.68 & 0.74 & 0.59 & 0.68 & 0.55 & 0.41 & 0.67 \\
RynnValue-8B~\cite{huang2026rynnvalue} & Qwen3-VL-8B & 1.6M+ & \underline{0.70} & 0.82 & 0.44 & 0.72 & 0.54 & 0.33 & 0.57 \\
\midrule
\ourmodel{}-4B (Ours) & Qwen3-VL-4B & 80K & \textbf{0.75}{\scriptsize$\pm$0.01} & \textbf{0.96}{\scriptsize$\pm$0.00} & \textbf{0.79}{\scriptsize$\pm$0.03} & \textbf{0.96}{\scriptsize$\pm$0.00} & \textbf{0.81}{\scriptsize$\pm$0.02} & \textbf{0.58}{\scriptsize$\pm$0.01} & \textbf{0.78}{\scriptsize$\pm$0.00} \\
\bottomrule
\end{tabular}%
}
\end{table*}

%% file: tables/eval_failure_detection.tex
\begin{table}[t]
\centering
\caption{\textbf{Zero-shot failure detection.} We report balanced accuracy (BalAcc) and F1 on RoboFAC and ViFailBack. Mean $\pm$ std over three trainings; best in \textbf{bold}, second-best \underline{underlined}.
}
\label{tab:failure_detection}
\setlength{\tabcolsep}{4pt}
\resizebox{\columnwidth}{!}{%
\begin{tabular}{l cc cc}
\toprule
& \multicolumn{2}{c}{RoboFAC~\cite{ye2025robofac}} & \multicolumn{2}{c}{ViFailBack~\cite{zeng2025diagnose}} \\
& \multicolumn{2}{c}{(\#trajs=1,204)} & \multicolumn{2}{c}{(\#trajs=5,202)} \\
\cmidrule(lr){2-3} \cmidrule(lr){4-5}
Model & BalAcc $\uparrow$ & F1 $\uparrow$ & BalAcc $\uparrow$ & F1 $\uparrow$ \\
\midrule
SOLE-R1~\cite{schroeder2026soler1} & 0.55 & 0.21 & 0.64 & 0.45 \\
Robo-Dopamine-2.0-8B~\cite{xu2026robodopamine20historyconditionedoodaware} & 0.65 & 0.53 & 0.66 & 0.51 \\
RynnValue-8B~\cite{huang2026rynnvalue} & 0.52 & 0.11 & 0.78 & 0.74 \\
Robometer-4B~\cite{liang2026robometer} & 0.80 & 0.81 & \underline{0.88} & \underline{0.87} \\
RoboReward-8B~\cite{lee2026roboreward} & \underline{0.81} & 0.82 & 0.61 & 0.38 \\
Guardian-8B~\cite{pacaud2027guardian} & \underline{0.81} & \underline{0.84} & 0.81 & 0.83 \\
\midrule
\ourmodel{}-4B (Ours) & \textbf{0.90}{\scriptsize$\pm$0.02} & \textbf{0.90}{\scriptsize$\pm$0.02} & \textbf{0.94}{\scriptsize$\pm$0.01} & \textbf{0.94}{\scriptsize$\pm$0.01} \\
\bottomrule
\end{tabular}%
}
\vspace{-1em}
\end{table}

%% file: figs/eval_onlineRL_LIBERO.tex
\begin{figure}[t]
    \centering
    \includegraphics[width=\linewidth]{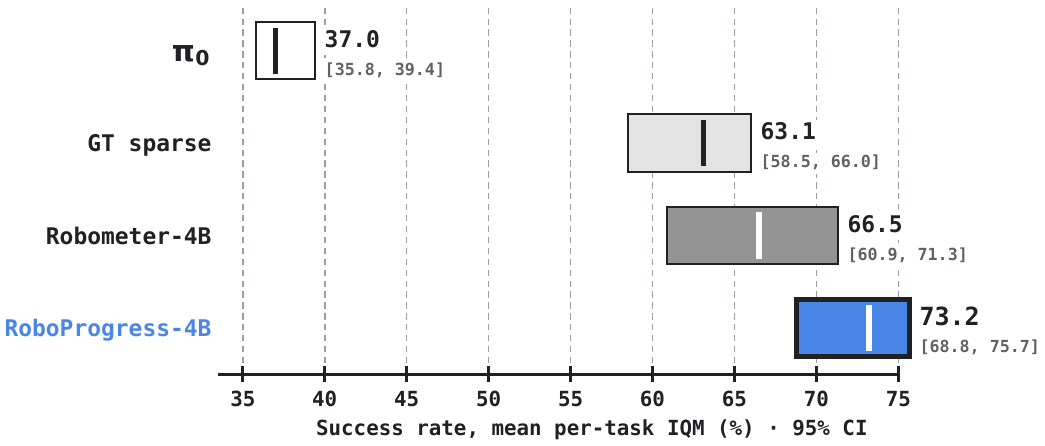}
    \caption{\textbf{Online RL on 10 unseen LIBERO tasks.} Success rate (IQM~\cite{agarwal2022deepreinforcementlearningedge} with 95\% bootstrap confidence intervals across 10 seeds) of $\pi_0$~\cite{black2024pi_0} policies trained with DSRL~\cite{wagenmaker2025steering} using different reward signals. The initial $\pi_0$ policy achieves 37.0\% mean per-task IQM.
    }
    \label{fig:eval_onlineRL_LIBERO}
    \vspace{-1.5em}
\end{figure}

%% file: figs/eval_afbc_real_robot_SR.tex
\begin{figure}[t]
    \centering
    \includegraphics[width=\linewidth]{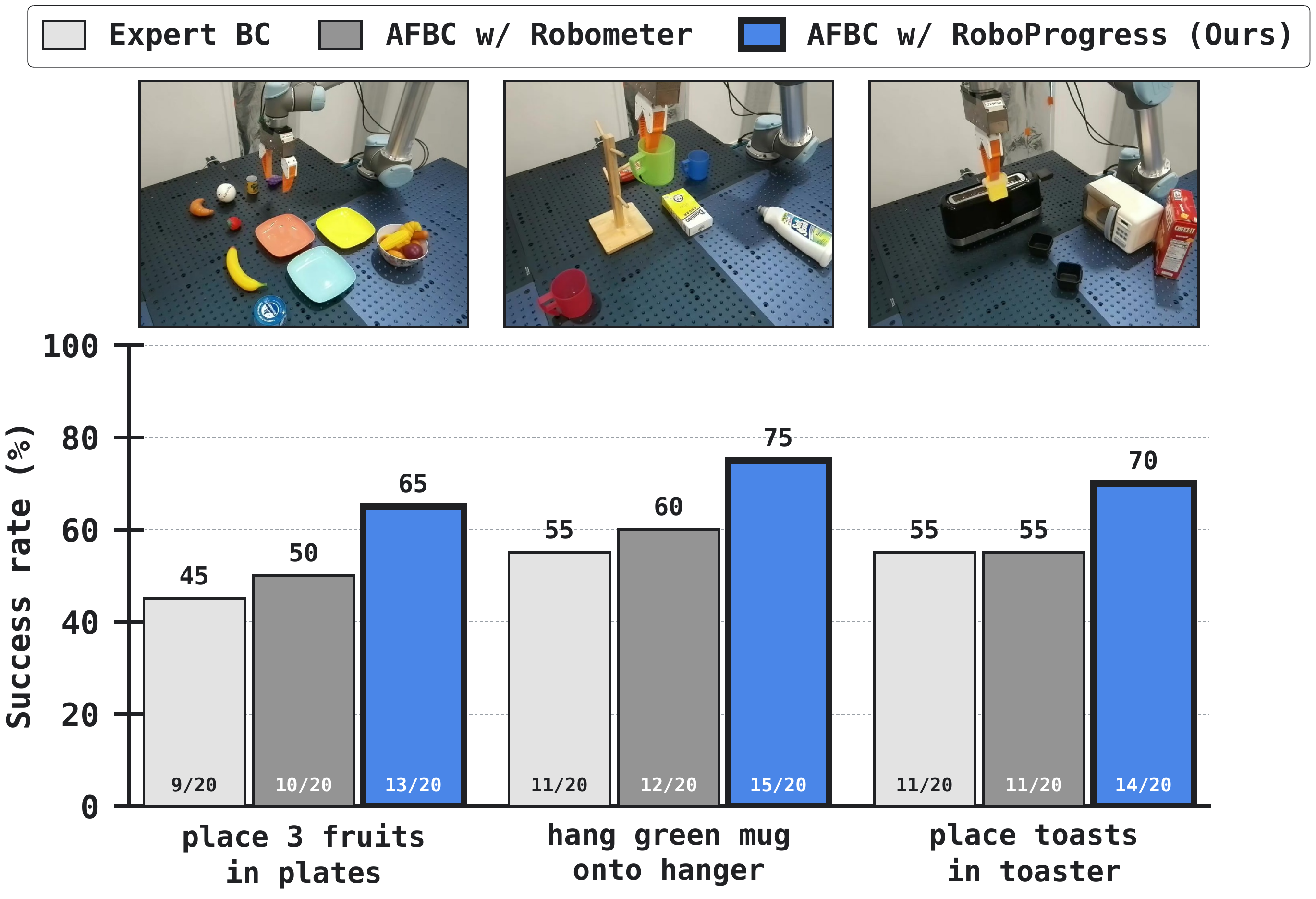}
    \caption{\textbf{Advantage-filtered behavior cloning (AFBC) on a real robot.} Success rate of $\pi_{0.5}$~\cite{intelligence2025pi05} policies trained with AFBC using Robometer~\cite{liang2026robometer} or \ourmodel{} as the reward model, evaluated across 3 tasks over 20 trials per task.
    }
    \label{fig:eval_afbc_real_robot_SR}
    \vspace{-1em}
\end{figure}

%% file: sec/6_conclusion.tex
\section{Conclusion}
\label{sec:conclusion}

We present \ourmodel, a robot reward model that estimates task progress through object grounding, multi-scale zoom-in, and subtask prediction.
By combining detailed views of task-relevant objects with the current manipulation phase, it grounds progress estimation in spatial and temporal evidence.
To support training and evaluation, we introduce \ourdata, combining automatically generated and annotated simulated failures with a manually annotated OOD test split.
%Our experiments show that 
\ourmodel improves progress estimation and failure detection with substantially fewer training videos, while providing useful signals for reinforcement learning and imitation learning.
The ablations highlight the complementary benefits from dense failure supervision, subtask grounding, and localized visual features.

\noindent\textbf{Limitations and future work.}
Our generated failures cover five modes in simulation, and \ourmodel uses only single-view vision.
Future work could broaden failure coverage with more realistic simulators and incorporate multiple views, robot proprioception, and touch modalities.

% First, dense failure supervision only comes from simulation covering five failure modes; real-world failures remain labeled at the trajectory level, and the grounding of real-world data is limited in coverage and consistency. 
% Second, RoboProgress relies on single-view visual observations and language, without using robot proprioception or multi-view perception. 
% Future work will investigate automatic progress labeling of real trajectories, using proprioception, and tackling longer-horizon tasks.

\section*{LLM Usage Statement}
\label{sec:llm-usage-section}

We used LLM-based assistants (ChatGPT, Claude Code) to edit and refine author-written text, to give feedback on the manuscript, and to assist with the design and analysis of experiments. LLMs also helped generate parts of the code and figures, which the authors reviewed, edited, and validated iteratively. Research ideas, claims, and conclusions are the authors' own, and the authors take full responsibility for all content.

\section*{Acknowledgments}
\label{sec:acknowledgments}

This work was performed using HPC resources from GENCI--IDRIS (Grant 2025-AD011015795R1, AD011018232, and AD011018228R1). We acknowledge EuroHPC Joint Undertaking for awarding us access to LUMI at CSC, Finland.
It was funded in part by the French government under management of Agence Nationale de la Recherche as part of the ``France 2030'' program, reference ANR-23-IACL-0008 (PR[AI]RIE-PSAI project), the ANR project 3D-GEM (ANR-25-CE23-7777-01), and the ANR project VideoPredict ANR-21-FAI1-0002-01. Cordelia Schmid would like to acknowledge the support by the K\"orber European Science Prize.

%% file: sec/supplementary/X_suppl.tex
\clearpage
\setcounter{page}{1}
\maketitlesupplementary

\appendix

% 1. Additional quantitative analysis
% 1.1 Subtask grounding vocabulary
% 1.2 Comparison of model designs under matched training data
% 1.3 Full ablation of the model components for all OOD benchmarks
% 1.4 1-pass vs. 2-pass training
% 1.5 Auxiliary supervision loss on the region tokens
% 1.6 Scaling laws # environments, # parameters

% 2 Model implementation details
% 2.1 Object grounding Head
% 2.2 Subtask grounding head
% --- list the 9 action primitives
% 2.3 Progress and Success head

% 3 Data Generation pipeline implementation
% 3.1 Breakdown: sources, action primitives, scenes, robots.
% 3.2 Progress Labelling rules
% 3.3 Grounding Labelling rules
% 3.4 OOD test set real-robot setup

% 4 Downstream evaluations details
% 4.1 OOD Progress Estimation details
% 4.2 Failure Detection details
% 4.3 Online RL details
% 4.4 Advantage-Filtered Behavior Cloning details

% 5. Qualitative visualizations
% 5.1 RoboProgBench training samples
% 5.1 Successful cases
% 5.2 Failure cases

% Table of contents of the supplementary material (clickable entries).
% Add a line in sec/supplementary/X_suppl_toc.tex whenever a (sub)section is added.
\input{sec/supplementary/X_suppl_toc}

% One file per section.
\input{sec/supplementary/X_suppl_quantitative}

\input{sec/supplementary/X_suppl_implementation}
\input{sec/supplementary/X_suppl_data_pipeline}
\input{sec/supplementary/X_suppl_downstream}
\input{sec/supplementary/X_suppl_qualitative}

%% file: sec/supplementary/X_suppl_toc.tex
% ---------------------------------------------------------------------
% Table of contents of the supplementary material (clickable entries).
% Add a line here whenever a (sub)section is added below.
\newcommand{\suppltocsec}[2]{\vspace{0.6em}\noindent\hyperref[#1]{\textbf{\ref*{#1}.\ #2}}\dotfill\textbf{\pageref*{#1}}\par}
\newcommand{\suppltocsub}[2]{\noindent\hangindent=3.2em\hspace{1.2em}\hyperref[#1]{\ref*{#1}.\ #2}\dotfill\pageref*{#1}\par}

\section*{Table of Contents}

\suppltocsec{sec:supp_quantitative}{Additional quantitative analysis}
\suppltocsub{sec:supp_subtask_vocabulary}{Open-vocabulary subtask grounding}
\suppltocsub{sec:supp_model_design_comparison}{Comparison of model designs under matched training data}
\suppltocsub{sec:supp_full_ablation}{Ablation of the model components for all OOD benchmarks}
\suppltocsub{sec:supp_scaling_laws}{Scaling with the number of simulation environments}

\suppltocsec{sec:supp_model_implementation}{Model implementation details}
\suppltocsub{sec:supp_training_details}{Training objective and optimization}
\suppltocsub{sec:supp_object_grounding_head}{Object grounding head}
\suppltocsub{sec:supp_subtask_grounding_head}{Subtask grounding head}
\suppltocsub{sec:supp_progress_success_head}{Progress and success head}

\suppltocsec{sec:supp_data_pipeline}{Data generation pipeline implementation}
\suppltocsub{sec:suppl_data_sources}{Breakdown: sources, action primitives, scenes, robots}
\suppltocsub{sec:supp_failure_generation}{Failure generation in simulation}
\suppltocsub{sec:supp_progress_labelling}{Progress labelling rules}
\suppltocsub{sec:supp_grounding_labelling}{Grounding labelling rules}
\suppltocsub{sec:suppl_real_robot_setup}{OOD test set real-robot setup}

\suppltocsec{sec:supp_downstream}{Downstream evaluation details}
\suppltocsub{sec:supp_ood_progress}{OOD progress estimation details}
\suppltocsub{sec:supp_failure_detection}{Failure detection details}
\suppltocsub{sec:supp_online_rl}{Online RL details}
\suppltocsub{sec:supp_afbc}{Advantage-filtered behavior cloning details}

\suppltocsec{sec:supp_qualitative}{Qualitative visualizations}
\suppltocsub{sec:supp_training_samples}{\ourdata{} training samples}
\suppltocsub{sec:supp_success_cases}{Predictions of RoboProgress}
\suppltocsub{sec:supp_failure_cases}{Failure cases}
\vspace{1em}
% ---------------------------------------------------------------------

%% file: sec/supplementary/X_suppl_quantitative.tex
%%%%%%%%%%%%%%%%%%%%%%%%%%%%%%%%%%%%%%%%%%%%%%%%%%%%%%%%%%%%%%%%%%%%%%%%
\section{Additional quantitative analysis}
\label{sec:supp_quantitative}
%%%%%%%%%%%%%%%%%%%%%%%%%%%%%%%%%%%%%%%%%%%%%%%%%%%%%%%%%%%%%%%%%%%%%%%%

\subsection{Open-vocabulary subtask grounding}
\label{sec:supp_subtask_vocabulary}
We analyze the effect of switching subtask grounding from a closed to an open vocabulary.
Our subtask head does not classify frames into a fixed label set: at each frame it projects the hidden state of the
$\langle\mathrm{subtask}\rangle_t$ token to a 384-d unit vector $z_t$, trained with an InfoNCE loss to match the embedding of the
frame's annotated subtask from a frozen sentence encoder (all-MiniLM-L6-v2~\cite{wang2020minilmdeepselfattentiondistillation}):
$\mathcal{L}_{\mathrm{sub}} = -\log \frac{\exp(z_t^\top e_t^+/\tau)}{\sum_{e \in \mathcal{E}} \exp(z_t^\top e/\tau)}$
with $\tau = 0.07$. The vocabulary is thus defined only by the candidate set $\mathcal{E}$, so the same architecture
supports open-vocabulary grounding unchanged. In \ourmodel{}-4B, $\mathcal{E}$ is a closed bank of 9 primitive verbs
(\eg \emph{pick}, \emph{pull}, \emph{slide}) following the RoboInter taxonomy~\cite{li2026robointer}. In the
open-vocabulary variant, each frame is supervised with its free-form subtask sentence (\eg \emph{grasp the marker},
\emph{place the marker in the cup}) from a bank of 92{,}943 training sentences. The candidates
are the clip's own sentences plus 32 sampled uniformly from the bank, and at test time a frame is decoded by cosine
similarity against its trajectory's sentences. Everything else is identical to \ourmodel{}-4B.

\input{tables/supplementary/eval_subtask_vocabulary}

As shown in \cref{tab:suppl_subtask_vocabulary}, the open-vocabulary head performs on par with the closed one
(average $\tau_a$ of $0.81 \pm 0.03$ vs.\ $0.78 \pm 0.01$). To check that it grounds subtasks, we annotated the 17
\ourdata{}-OOD tasks with ordered subtask sentences: decoding each frame against its task's sentences reaches a top-1
accuracy of $0.71 \pm 0.01$, on a finer-grained task than the closed head's, which predicts the right verb on
83.8\% of the frames.
The gain on ManiRewardBench ($\tau_a$ of $0.89$ vs.\ $0.79$) comes from tasks that a single primitive spans from start to
end, such as \emph{push the puzzles to spell word GO}. There the closed vocabulary assigns one label (\emph{push}) to
the whole episode, so the subtask state says little about how far the execution has gone. The open head changes state
within the episode in $95\%$ of cases, against $43\%$ for the closed head, and completed executions reach a $19\%$
higher final progress. On all other primitives both heads agree within $0.03$ progress.
Free-form language thus matches the closed vocabulary overall, improves it on tasks that a single primitive cannot
divide into phases, and resolves which object is manipulated and which step is under way, making open-vocabulary
subtask grounding a beneficial variant of our design.

\input{tables/supplementary/supp_model_design_comparison}
\input{tables/supplementary/supp_full_ablation}
\subsection{Comparing Models Trained on the Same Data}
\label{sec:supp_model_design_comparison}

In this section, we further isolate the contributions of the proposed \ourmodel{} model components from the dataset contribution. We retrain Robometer~\cite{liang2026robometer}\footnote{Other relevant baselines, such as RynnValue~\cite{huang2026rynnvalue}, RoboReward~\cite{lee2026roboreward}, SOLE-R1~\cite{schroeder2026soler1}, and NimCritic~\cite{xu2026nimcritic}, do not provide open-source training pipelines, preventing us from retraining them on \ourdata{}.} from scratch on our \ourdata{} data to help distinguish the benefits of the dataset from those of the architecture. We report results in \cref{tab:supp_model_design_comparison}. Our reproduction matches the performance of the released Robometer checkpoint while using 12$\times$ less training data (80K \vs 1M+ videos). Under the same training data, \ourmodel{} still outperforms Robometer on most metrics, showing that its gains over Robometer do not come only from the data but also from the method design.

\subsection{Component ablation across benchmarks}
\label{sec:supp_full_ablation}

In \cref{tab:supp_full_ablation}, we provide an extended version of the ablation table from \cref{tab:ablations}. The full model obtains the best $\tau_a$ on all three benchmarks. Subtask grounding and region zoom-in bring consistent gains, whereas object box prediction alone mainly helps on \ourdata-OOD: on the two other benchmarks, its benefit appears once the predicted boxes are used to zoom in on the object.

\subsection{Ablation on data scaling}
\label{sec:supp_scaling_laws}

\input{figs/supplementary/supp_scaling_simulators}

% \noindent\textbf{Number of simulation environments.}
We study how \ourmodel scales with the diversity of its simulated training data. We keep the real-world training data unchanged and add simulated trajectories from 0, 3, 6, 10 and all 14 environments of \ourdata, where 0 corresponds to training on real-world data only.
As shown in \cref{fig:supp_scaling_simulators}, most metrics improve with the number of environments.
The gains are largest on the metrics that evaluate dense progress on \ourdata-OOD: VOC$^{*}$ increases monotonically from $0.19$ to $0.58$ and PTA from $0.56$ to $0.78$.
Real-world data alone contains few executions with decreasing progress, which the simulated failures provide.
Three environments already bring a large part of the gain, but no metric saturates at 14 environments, which suggests that adding further environments would continue to improve the model.

%% file: tables/supplementary/eval_subtask_vocabulary.tex
\begin{table}[h]
\centering
\caption{\textbf{Open vs.\ closed subtask vocabulary.} OOD progress estimation of \ourmodel{}-4B trained with a closed subtask vocabulary (9 action primitives) or an open vocabulary (93K free-form subtask sentences). Mean $\pm$ std over training runs; best in \textbf{bold}.}
\label{tab:suppl_subtask_vocabulary}
\setlength{\tabcolsep}{3pt}
\resizebox{\columnwidth}{!}{%
\begin{tabular}{l cc cc ccc}
\toprule
 & \multicolumn{2}{c}{RBM-EVAL-OOD} & \multicolumn{2}{c}{ManiRewardBench} & \multicolumn{3}{c}{\ourdata{}-OOD} \\
\cmidrule(lr){2-3} \cmidrule(lr){4-5} \cmidrule(lr){6-8}
Subtask vocabulary & $\tau_a$ $\uparrow$ & VOC $\uparrow$ & $\tau_a$ $\uparrow$ & VOC $\uparrow$ & $\tau_a$ $\uparrow$ & VOC$^{*}$ $\uparrow$ & PTA $\uparrow$ \\
\midrule
Closed (9 primitives) & \textbf{0.75}{\scriptsize$\pm$0.01} & \textbf{0.96}{\scriptsize$\pm$0.00} & 0.79{\scriptsize$\pm$0.03} & 0.96{\scriptsize$\pm$0.00} & \textbf{0.81}{\scriptsize$\pm$0.02} & \textbf{0.58}{\scriptsize$\pm$0.01} & \textbf{0.78}{\scriptsize$\pm$0.00} \\
Open (93K sentences) & 0.73{\scriptsize$\pm$0.02} & \textbf{0.96}{\scriptsize$\pm$0.01} & \textbf{0.89}{\scriptsize$\pm$0.03} & \textbf{0.97}{\scriptsize$\pm$0.00} & \textbf{0.81}{\scriptsize$\pm$0.03} & 0.56{\scriptsize$\pm$0.05} & 0.77{\scriptsize$\pm$0.02} \\
\bottomrule
\end{tabular}%
}
\end{table}

%% file: tables/supplementary/supp_model_design_comparison.tex
\begin{table*}[t]
\centering
\caption{\textbf{Comparison of model designs under matched training data.} All models are evaluated on RBM-EVAL-OOD, ManiRewardBench, and \ourdata{}-OOD. ``Training data'' gives the dataset each model is trained on and its number of training videos; rows trained on \ourdata{} use its 80K-trajectory training split, while the RBM-1M row reports the released Robometer checkpoint. Mean $\pm$ std over three training runs. Under the same training data, \ourmodel{} outperforms Robometer.}
\label{tab:supp_model_design_comparison}
\resizebox{\textwidth}{!}{%
\begin{tabular}{llcccccccc}
\toprule
\multirow{2}{*}{Models} & \multicolumn{2}{c}{Training data} & \multicolumn{2}{c}{RBM-EVAL-OOD} & \multicolumn{2}{c}{ManiRewardBench} & \multicolumn{3}{c}{\ourdata{}-OOD} \\
\cmidrule(lr){2-3} \cmidrule(lr){4-5} \cmidrule(lr){6-7} \cmidrule(lr){8-10}
 & Dataset & \#Videos & $\tau_a$ $\uparrow$ & VOC $\uparrow$ & $\tau_a$ $\uparrow$ & VOC $\uparrow$ & $\tau_a$ $\uparrow$ & VOC$^{*}$ $\uparrow$ & PTA \\
\midrule
\ourmodel{}-4B & \ourdata{} & 80K & 0.75{\scriptsize$\pm$0.01} & 0.96{\scriptsize$\pm$0.00} & 0.79{\scriptsize$\pm$0.03} & 0.96{\scriptsize$\pm$0.00} & 0.81{\scriptsize$\pm$0.02} & 0.58{\scriptsize$\pm$0.01} & 0.78{\scriptsize$\pm$0.00} \\
\midrule
Robometer-4B & RBM-1M~\cite{liang2026robometer} & 1M+ & 0.64 & 0.95 & 0.64 & 0.91 & 0.67 & 0.31 & 0.65 \\
Robometer-4B & \ourdata{} & 80K & 0.62{\scriptsize$\pm$0.02} & 0.96{\scriptsize$\pm$0.00} & 0.63{\scriptsize$\pm$0.02} & 0.94{\scriptsize$\pm$0.01} & 0.73{\scriptsize$\pm$0.02} & 0.52{\scriptsize$\pm$0.00} & 0.75{\scriptsize$\pm$0.01} \\
\bottomrule
\end{tabular}%
}
\end{table*}

%% file: tables/supplementary/supp_full_ablation.tex
\begin{table*}[t]
\centering
\small
\setlength{\tabcolsep}{6pt}
\caption{\textbf{Component ablations on all OOD benchmarks.}
Extended version of \cref{tab:ablations}.
Each row adds one component to the preceding configuration.
The final row is the full \ourmodel.
Mean $\pm$ std over three training runs; best in \textbf{bold}.
}
\label{tab:supp_full_ablation}
\begin{tabular}{@{}lccccccc@{}}
\toprule
& \multicolumn{2}{c}{RBM-EVAL-OOD}
& \multicolumn{2}{c}{ManiRewardBench}
& \multicolumn{3}{c}{\ourdata-OOD} \\
& \multicolumn{2}{c}{\footnotesize (6 subsets, \#trajs=571)}
& \multicolumn{2}{c}{\footnotesize (\#trajs=653)}
& \multicolumn{3}{c}{\footnotesize (\#trajs=1,094)} \\
\cmidrule(lr){2-3} \cmidrule(lr){4-5} \cmidrule(l){6-8}
Configuration
& $\tau_a$ $\uparrow$
& VOC $\uparrow$
& $\tau_a$ $\uparrow$
& VOC $\uparrow$
& $\tau_a$ $\uparrow$
& VOC$^{*} \uparrow$
& PTA $\uparrow$ \\
\midrule
Real data only
& $0.56{\scriptstyle\pm0.03}$
& $\mathbf{0.97}{\scriptstyle\pm0.01}$
& $0.60{\scriptstyle\pm0.03}$
& $\mathbf{0.98}{\scriptstyle\pm0.01}$
& $0.65{\scriptstyle\pm0.03}$
& $0.17{\scriptstyle\pm0.02}$
& $0.58{\scriptstyle\pm0.01}$ \\
\quad + Simulated data
& $0.61{\scriptstyle\pm0.03}$
& $0.96{\scriptstyle\pm0.00}$
& $0.64{\scriptstyle\pm0.00}$
& $0.97{\scriptstyle\pm0.00}$
& $0.70{\scriptstyle\pm0.00}$
& $0.48{\scriptstyle\pm0.02}$
& $0.73{\scriptstyle\pm0.01}$ \\
\quad + Frame sampling
& $0.70{\scriptstyle\pm0.03}$
& $0.95{\scriptstyle\pm0.01}$
& $0.69{\scriptstyle\pm0.03}$
& $0.97{\scriptstyle\pm0.01}$
& $0.76{\scriptstyle\pm0.01}$
& $0.50{\scriptstyle\pm0.02}$
& $0.73{\scriptstyle\pm0.01}$ \\
\quad + Subtask grounding
& $0.72{\scriptstyle\pm0.04}$
& $0.96{\scriptstyle\pm0.00}$
& $0.71{\scriptstyle\pm0.03}$
& $0.97{\scriptstyle\pm0.00}$
& $0.77{\scriptstyle\pm0.02}$
& $0.54{\scriptstyle\pm0.01}$
& $0.76{\scriptstyle\pm0.01}$ \\
\quad + Object grounding
& $0.70{\scriptstyle\pm0.01}$
& $0.96{\scriptstyle\pm0.00}$
& $0.70{\scriptstyle\pm0.01}$
& $0.97{\scriptstyle\pm0.00}$
& $0.79{\scriptstyle\pm0.02}$
& $0.55{\scriptstyle\pm0.01}$
& $0.77{\scriptstyle\pm0.00}$ \\
\quad + Region zoom-in
& $\mathbf{0.75}{\scriptstyle\pm0.01}$
& $0.96{\scriptstyle\pm0.00}$
& $\mathbf{0.79}{\scriptstyle\pm0.03}$
& $0.96{\scriptstyle\pm0.00}$
& $\mathbf{0.81}{\scriptstyle\pm0.02}$
& $\mathbf{0.58}{\scriptstyle\pm0.01}$
& $\mathbf{0.78}{\scriptstyle\pm0.00}$ \\
\bottomrule
\end{tabular}
\end{table*}

%% file: figs/supplementary/supp_scaling_simulators.tex
\begin{figure*}[t]
    \centering
    \includegraphics[width=\textwidth]{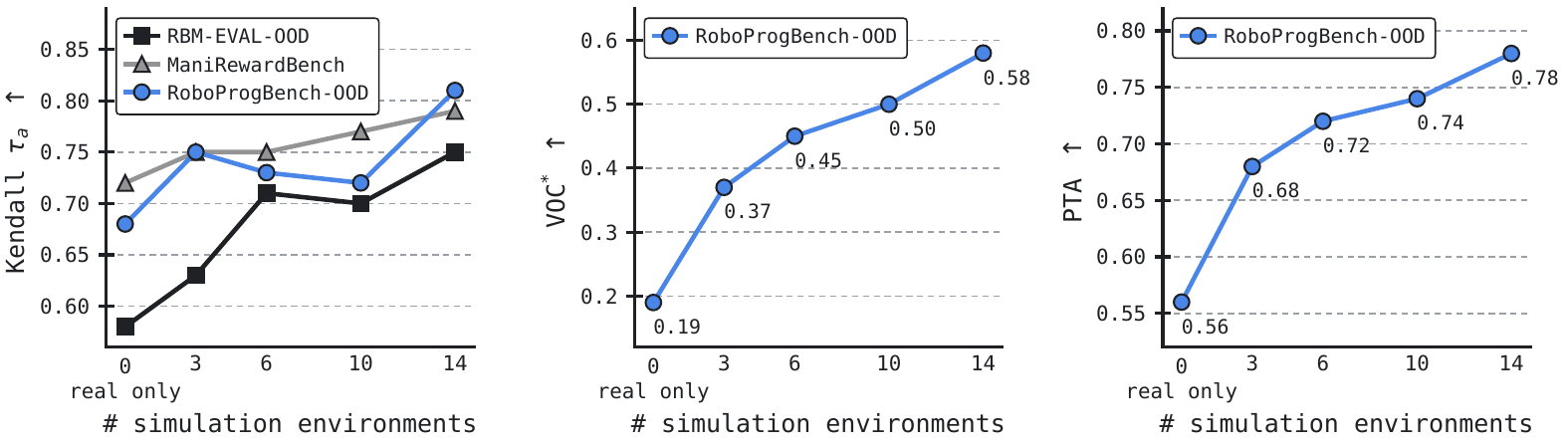}
    \caption{\textbf{Scaling with the number of simulation environments.}
    OOD progress estimation of \ourmodel trained with simulated trajectories from a growing number of environments, the real-world training data being unchanged.
    0 corresponds to training on real-world data only and 14 to the full \ourdata training set.
    Left: Kendall $\tau_a$ on the three OOD benchmarks.
    Middle and right: VOC$^{*}$ and PTA on \ourdata-OOD.
    }
    \label{fig:supp_scaling_simulators}
\end{figure*}

%% file: sec/supplementary/X_suppl_implementation.tex
%%%%%%%%%%%%%%%%%%%%%%%%%%%%%%%%%%%%%%%%%%%%%%%%%%%%%%%%%%%%%%%%%%%%%%%%
\section{Model implementation details}
\label{sec:supp_model_implementation}
%%%%%%%%%%%%%%%%%%%%%%%%%%%%%%%%%%%%%%%%%%%%%%%%%%%%%%%%%%%%%%%%%%%%%%%%

This section completes the description of \ourmodel given in \cref{sec:method}.
\Cref{tab:supp_heads} summarizes the modules added to the VLM and \cref{tab:supp_hparams} lists all hyperparameters.

\input{tables/supplementary/supp_model_heads}

\subsection{Training objective and optimization}
\label{sec:supp_training_details}

\noindent\textbf{Overall objective.}
The four losses of \cref{sec:method_objectives} are summed into a single objective:
\begin{equation}
    \mathcal L
    = \mathcal L_{\mathrm{prog}}
    + \mathcal L_{\mathrm{succ}}
    + \lambda_{\mathrm{obj}}\,\mathcal L_{\mathrm{obj}}
    + \lambda_{\mathrm{sub}}\,\mathcal L_{\mathrm{sub}},
\end{equation}
with $\lambda_{\mathrm{obj}}=\lambda_{\mathrm{sub}}=0.5$.
Inside $\mathcal L_{\mathrm{obj}}$, we follow DETR~\cite{carion2020detr} and set $\alpha_{l_1}=5$ and $\alpha_{g}=2$.
Each loss is averaged over the frames that carry the corresponding annotation, so a trajectory without object boxes or subtask labels still contributes to the progress and success losses.

\noindent\textbf{Optimization.}
The vision encoder and its projector are frozen.
We fine-tune all the weights of the language model (no low-rank adapters), together with the new special tokens, the prediction heads and the region embeddings.
We train with AdamW~\cite{loshchilov2019decoupledweightdecayregularization} for 1{,}500 steps with an effective batch size of 64, and keep the best checkpoint on held-out validation splits of the training sources.
We performed no extensive hyperparameter sweep and instead relied on parameter choices from prior work~\cite{liang2026robometer,lee2026roboreward,xu2026robodopamine20historyconditionedoodaware,carion2020detr}.

\noindent\textbf{Input format.}
Each clip contains $T=8$ frames, resized to a longer side of at most 480 pixels and encoded into 67 visual tokens on average.
A visual token is a token passed to the language model, \ie, the output of the $2\times2$ patch merger of Qwen3-VL, which covers $32\times32$ pixels.
With the instruction, the special tokens and the region tokens, a clip is a sequence of about 825 tokens.

\noindent\textbf{Training stages.}
The two stages of \cref{sec:method_objectives} are two successive phases of training.
In the first one, no region features are used: the $\langle\mathrm{region}\rangle_t$ positions hold a learned placeholder embedding, and the model learns to localize the object from the full frames.
In the second one, these positions hold the region features computed from the boxes predicted by the model (\cref{sec:supp_object_grounding_head}).
The boxes are detached before cropping, so the box head only receives gradients from $\mathcal L_{\mathrm{obj}}$.
The sequence is processed causally in a single pass: as $\langle\mathrm{obj}\rangle_t$ precedes the region tokens of its own frame, the box of frame $t$ is predicted before these tokens are encoded.

\input{tables/supplementary/supp_training_hparams}

\subsection{Object grounding head}
\label{sec:supp_object_grounding_head}

\noindent\textbf{Box head.}
The box head maps the final hidden state of $\langle\mathrm{obj}\rangle_t$ to a box $\hat b_t=(x_1,y_1,x_2,y_2)$ in normalized image coordinates.
Its last layer is initialized so that every box is centered in the image at the start of training, which avoids degenerate boxes for which the GIoU term gives a poor training signal.

\noindent\textbf{Region crops.}
The predicted box defines two regions per frame: the \emph{object} region is the box itself, and the \emph{context} region is the box scaled by $2.5\times$ around its center.
Each region is cropped from the frame, resized to $192\times192$ pixels and encoded by the frozen vision encoder into $6\times6$ visual tokens, which we average-pool into a $3\times3$ grid of region tokens.

This zoom changes how much of the visual input covers the object.
The manipulated objects of \ourdata-OOD cover $1.1\%$ of the image on average, \ie, less than one of the 67 visual tokens of a frame.
The 9 tokens of the object region thus describe the object with more than ten times more tokens than the frame does, and the context region adds 9 more (\cref{fig:supp_zoom_tokens}).

\input{figs/supplementary/supp_zoom_tokens}

\noindent\textbf{Region embeddings.}
Let $f_{t,r,i}$ be the pooled feature of cell $i$ of region $r\in\{\text{object},\text{context}\}$ in frame $t$, and $b_{t,r}\in[0,1]^4$ the coordinates of this region.
The input embedding of the corresponding region token is
\begin{equation}
    e_{t,r,i} = f_{t,r,i} + u_r + \phi(b_{t,r}),
\end{equation}
where $u_r$ is a learned region-type embedding and $\phi$ is a two-layer MLP.
The type embedding tells the model whether a token comes from the tight or the enlarged crop, and $\phi(b_{t,r})$ where the crop lies in the frame, information that is lost when cropping.
Both terms are initialized to zero, so that a region token is initially the pooled visual feature alone.

\subsection{Subtask grounding head}
\label{sec:supp_subtask_grounding_head}

\noindent\textbf{Vocabulary.}
The closed vocabulary contains 9 action primitives, whose taxonomy we draw from RoboInter~\cite{li2026robointer}: \emph{pick}, \emph{place}, \emph{push}, \emph{pull}, \emph{press}, \emph{twist}, \emph{slide}, \emph{fold} and \emph{manipulate}.
Each frame is labeled with the primitive of the subtask under way (see \cref{sec:supp_grounding_labelling}).

\noindent\textbf{Head and targets.}
The subtask head projects the final hidden state of $\langle\mathrm{subtask}\rangle_t$ into the embedding space of a frozen text encoder, all-MiniLM-L6-v2~\cite{wang2020minilmdeepselfattentiondistillation}, and its output is $\ell_2$-normalized to give $z_t$.
The targets are the normalized text embeddings of the primitive names.
The candidate set $\mathcal E$ of $\mathcal L_{\mathrm{sub}}$ is the full vocabulary: the annotated primitive is the positive and the 8 others are the negatives.
At inference, the predicted subtask is the primitive whose embedding has the highest cosine similarity with $z_t$.
Since the head predicts an embedding and not a class index, the same architecture supports free-form subtask descriptions, which we study in \cref{sec:supp_subtask_vocabulary}.

\subsection{Progress and success head}
\label{sec:supp_progress_success_head}

We adopt the progress and success heads of Robometer~\cite{liang2026robometer}, which casts progress estimation as distributional classification~\cite{bellemare2017distributionalperspectivereinforcementlearning,farebrother2024stopregressingtrainingvalue,liang2026robometer}.

\noindent\textbf{Progress head.}
The progress head maps the final hidden state of $\langle\mathrm{prog}\rangle_t$ to a distribution $\pi_t$ over $K=10$ bins, whose centers $c_k=\frac{k-1}{K-1}$ are uniformly spaced in $[0,1]$.
The soft target $q_t$ splits the mass of $p_t$ between the two centers $c_j\le p_t\le c_{j+1}$ that surround it, in proportion to their proximity:
\begin{equation}
    q_{t,j+1} = (K-1)\,(p_t-c_j),
    \qquad
    q_{t,j} = 1-q_{t,j+1},
\end{equation}
so that the expectation $\sum_k c_k q_{t,k}$ is exactly $p_t$.

\noindent\textbf{Success head.}
The success head maps the same hidden state to a completion logit $\hat s_t$, trained with a per-frame binary cross-entropy.
Positives are the frames at which the task is completed.
Negatives are the frames whose progress target is below $0.5$, and all frames of real failed and suboptimal trajectories.
The remaining frames of successful trajectories are ignored, and the minority class is reweighted in each batch to balance the two classes.

%% file: tables/supplementary/supp_model_heads.tex
\begin{table*}[t]
\centering
\small
\setlength{\tabcolsep}{4pt}
\caption{\textbf{Modules added to the VLM.}
$d=2560$ is the hidden size of Qwen3-VL-4B.
The four heads share the same two-layer design, MLP$(d\!\rightarrow\!d/2\!\rightarrow\!n)$: a linear layer, layer normalization, a GELU activation, dropout with rate $0.1$, and an output linear layer of size $n$.
Each head reads the final hidden state of its token.
}
\label{tab:supp_heads}
\begin{tabular}{@{}lllll@{}}
\toprule
Module & Input & Architecture & Output & Loss \\
\midrule
Object box head & $\langle\mathrm{obj}\rangle_t$ & MLP$(d\!\rightarrow\!d/2\!\rightarrow\!4)$, sigmoid & box $\hat b_t\in[0,1]^4$ & $\mathcal L_{\mathrm{obj}}$ \\
Subtask head & $\langle\mathrm{subtask}\rangle_t$ & MLP$(d\!\rightarrow\!d/2\!\rightarrow\!384)$, $\ell_2$ norm. & embedding $z_t$ & $\mathcal L_{\mathrm{sub}}$ \\
Progress head & $\langle\mathrm{prog}\rangle_t$ & MLP$(d\!\rightarrow\!d/2\!\rightarrow\!10)$, softmax & $\pi_t$ over $K=10$ bins & $\mathcal L_{\mathrm{prog}}$ \\
Success head & $\langle\mathrm{prog}\rangle_t$ & MLP$(d\!\rightarrow\!d/2\!\rightarrow\!1)$ & logit $\hat s_t$ & $\mathcal L_{\mathrm{succ}}$ \\
\midrule
Region-type embedding & region index & lookup table, $2\times d$ & $u_r\in\mathbb R^{d}$ & -- \\
Box-coordinate embedding & region box & MLP$(4\!\rightarrow\!256\!\rightarrow\!d)$, GELU & $\phi(b_{t,r})\in\mathbb R^{d}$ & -- \\
\bottomrule
\end{tabular}
\end{table*}

%% file: tables/supplementary/supp_training_hparams.tex
\begin{table}[t]
\centering
\small
\setlength{\tabcolsep}{4pt}
\caption{\textbf{Hyperparameters of \ourmodel.}}
\label{tab:supp_hparams}
\begin{tabular}{@{}ll@{}}
\toprule
Hyperparameter & Value \\
\midrule
\multicolumn{2}{@{}l}{\emph{Model}} \\
VLM backbone & Qwen3-VL-4B-Instruct \\
Text encoder (subtasks) & all-MiniLM-L6-v2, frozen \\
Frozen modules & vision encoder, projector \\
Trained modules & LLM, new tokens, heads, \\
 & region embeddings \\
Frames per clip $T$ & 8 \\
Frame size & longer side $\leq 480$ px \\
Progress bins $K$ & 10 \\
Subtask vocabulary & 9 action primitives \\
Head dropout & 0.1 \\
\midrule
\multicolumn{2}{@{}l}{\emph{Region encoding}} \\
Regions per frame & 2 (object, context) \\
Context scale & $2.5\times$ \\
Crop size & $192\times192$ px \\
Tokens per region & $6\times6$, pooled to $3\times3$ \\
Region tokens per frame & 18 \\
\midrule
\multicolumn{2}{@{}l}{\emph{Loss}} \\
$\mathcal L_{\mathrm{prog}}$, $\mathcal L_{\mathrm{succ}}$ weights & 1, 1 \\
$\lambda_{\mathrm{obj}}$, $\lambda_{\mathrm{sub}}$ & 0.5, 0.5 \\
$\alpha_{l_1}$, $\alpha_{g}$ & 5, 2 \\
Temperature $\tau$ & 0.07 \\
\midrule
\multicolumn{2}{@{}l}{\emph{Optimization}} \\
Optimizer & AdamW \\
Learning rate & $2\times10^{-5}$ \\
Schedule & cosine, $10\%$ linear warmup \\
Weight decay & 0.01 \\
Gradient clipping & norm 10 \\
Effective batch size & 64 \\
Training steps & 1{,}500 \\
Checkpoint selection & best on validation set \\
Precision & \texttt{bfloat16} \\
Hardware & 2 H100 GPUs, about 6 hours \\
\bottomrule
\end{tabular}
\end{table}

%% file: figs/supplementary/supp_zoom_tokens.tex
\begin{figure}[t]
    \centering
    \includegraphics[width=\linewidth]{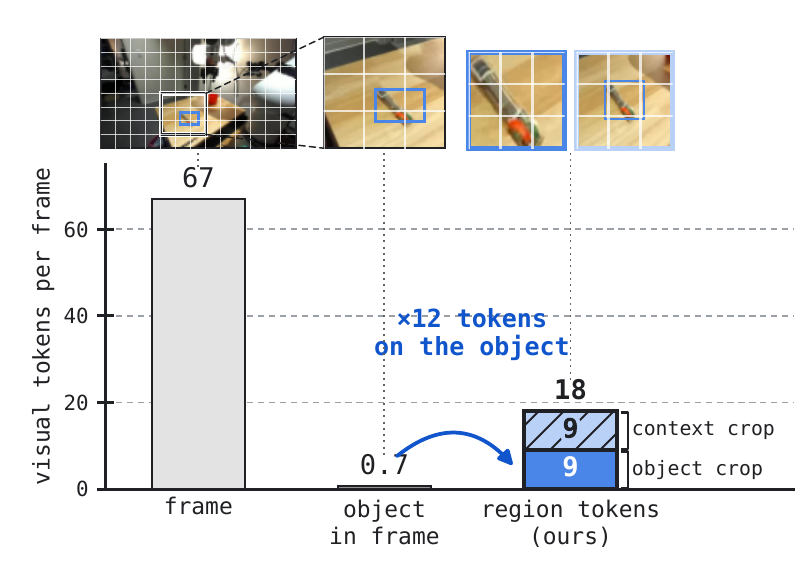}
    \caption{\textbf{Zoom effect of the region tokens.}
    Number of visual tokens per frame passed to the language model.
    A frame is encoded into 67 visual tokens on average, and the manipulated object, which covers $1.1\%$ of the image, into less than one.
    The 18 region tokens of \ourmodel describe the object crop with 9 tokens, 12 times more, and its $2.5\times$ context crop with 9 more.
    }
    \label{fig:supp_zoom_tokens}
\end{figure}

%% file: sec/supplementary/X_suppl_data_pipeline.tex
%%%%%%%%%%%%%%%%%%%%%%%%%%%%%%%%%%%%%%%%%%%%%%%%%%%%%%%%%%%%%%%%%%%%%%%%
\section{Data generation details}
\label{sec:supp_data_pipeline}
%%%%%%%%%%%%%%%%%%%%%%%%%%%%%%%%%%%%%%%%%%%%%%%%%%%%%%%%%%%%%%%%%%%%%%%%

This section completes the description of \ourdata given in \cref{sec:dataset}: the data sources, the generation of failures in simulation, the progress and grounding labels, and the setup of \ourdata-OOD.

\subsection{Dataset overview}
\label{sec:suppl_data_sources}

\noindent\textbf{Simulated data.}
The simulated training set is built on 14 simulation benchmarks: RoboCasa~\cite{robocasa365}, LIBERO~\cite{liu2023libero}, RoboLab~\cite{yang2026robolab}, VLABench~\cite{zhang2024vlabench}, ManiSkill~\cite{taomaniskill3}, RLBench~\cite{james2020rlbench}, MimicGen~\cite{mandlekar2023mimicgen}, PolaRiS~\cite{jain2025polarisscalablerealtosimevaluations}, X2Real~\cite{ruan2026x2realextensivesimulationbenchmark}, RoboDojo~\cite{chen2026robodojo}, RoboTwin~\cite{robotwin2025cvpr}, ABC~\cite{abc2026}, SO-101-Bench~\cite{hickok2026so101benchaccessiblespatial} and SimplerEnv~\cite{li24simpler}.

\noindent\textbf{Real-world data.}
The 55k real-world trajectories come from the following public datasets: Open X-Embodiment~\cite{open_x_embodiment_rt_x_2023} subsets such as BridgeData~V2~\cite{walke2023bridgedata} and RT-1~\cite{brohan2023rt1roboticstransformerrealworld}, AgiBot World~\cite{contributors2026agibotworldcolosseolargescale}, Galaxea Open-World~\cite{galaxea2025}, Humanoid Everyday~\cite{zhao2026humanoideverydaycomprehensiverobotic}, MolmoAct~\cite{lee2025molmoactactionreasoningmodels}, PH2D~\cite{qiu2025humanoidpolicyhumanph2d}, H2R~\cite{xie2025h2rhuman2robotlearningrobotactions} and RH20T~\cite{fang2024rh20t}, RoboArena~\cite{atreya2025roboarena}, SOAR~\cite{soarzhou2024autonomous}, AutoEval~\cite{zhou2025autoeval}, FINO-Net~\cite{inceoglu2020finonet} and RoboReward~\cite{lee2026roboreward}, and the DROID~\cite{khazatsky2024droid} and RH20T trajectories annotated by RoboInter~\cite{li2026robointer}.

\noindent\textbf{Validation split.}
We hold out 2\% of the source demonstrations of each simulated task for validation.

\subsection{Failure generation in simulation}
\label{sec:supp_failure_generation}

\noindent\textbf{Source demonstrations.}
We use the demonstrations released with each benchmark, or scripted experts.
We replay the recorded actions from the initial state of each demonstration, and only keep the replays that end with a task success.

\noindent\textbf{Event detection.}
Events are detected from consecutive simulator states with the rules of \cref{tab:supp_sim_events}.
They are used to schedule the perturbations, to verify their outcome and to anchor the progress labels.

\input{tables/supplementary/supp_sim_events}
\input{tables/supplementary/supp_perturbations}

\noindent\textbf{Perturbations.}
\Cref{tab:supp_perturbations} details the five failure modes of \cref{sec:dataset_failure_generation}.
A perturbed rollout replays the recorded actions up to the trigger, so a failure and its successful replay are identical up to that frame.
Triggers are placed on the events of the replay, \eg, between the lift and the release for a slip, and their timing and magnitude are sampled at random.
For a wrong object, the distractor is of the same category as the intended object when possible; ManiSkill and SimplerEnv scenes contain no distractor, so we add two per scene.
We generate one failure per demonstration, with a failure mode sampled at random among those that apply to the task.

\noindent\textbf{Outcome validation.}
A perturbation does not always produce the intended failure: the grasp may hold despite the offset, or the dropped object may land on the target.
We keep a perturbed rollout only if the event that verifies its mode is detected (\cref{tab:supp_perturbations}) and the task does not succeed afterwards.
Otherwise, we retry with new random parameters, then with the next mode.
\Cref{fig:supp_sim_failure_stats} shows the resulting failures per environment.

\input{figs/supplementary/supp_sim_failure_stats}

\noindent\textbf{Rendering.}
We render third-person cameras only, except for RoboLab and PolaRiS for which we also keep the wrist view. 
In most environments, we randomize the background, the table texture and the lighting for each demonstration; a replay and its failure share the same appearance.

\subsection{Progress labelling rules}
\label{sec:supp_progress_labelling}

\noindent\textbf{Successful replays.}
The subtask timeline of a replay has $S$ subtasks, whose boundaries are placed on its verified events: a pick ends at the verified grasp and a place at the verified placement.
Following \cref{sec:dataset_failure_generation}, the progress of frame $t$ is $p_t = \frac{k_t + f_t}{S}$, where $k_t$ is the number of completed subtasks and $f_t \in [0,1]$ the partial progress within the current subtask, so that progress goes from $\frac{k}{S}$ to $\frac{k+1}{S}$ over subtask $k$.
In a reaching subtask, $f_t$ is the fraction of the initial gripper-to-object distance that has been closed. This introduces progress plateaus and varying ramps depending on how the gripper behaves. 
In subtasks without such a distance signal, $f_t$ is interpolated linearly in time.

\noindent\textbf{Generated failures.}
The label of a failure is the label of its replay up to the trigger.
Once the failure event is verified, progress falls to the value given in \cref{tab:supp_perturbations} with a linear ramp from the trigger to this event, and stays constant if nothing is undone. An imprecise grasp is the exception: the label stays constant while the gripper remains at the object, and falls as the gripper moves away.
The subtasks completed before the trigger keep their credit, and those undone by the failure, \eg, by a dropped object, lose it.

\noindent\textbf{Real-world trajectories.}
Real successes use a target that is linear in the frame index over the whole trajectory.
Real failures carry no progress target.

\noindent\textbf{Clip sampling and synthetic failures.}
A training clip contains the first frame of a trajectory and 7 other frames sampled at random, each with the progress label of its position in the trajectory.
Each sample pairs a successful clip with a non-successful clip of the same task.
The latter is a recorded failure of this task when one exists, or one of three synthetic failures~\cite{zhang2025rewind,liang2026robometer,lee2026roboreward}, illustrated in \cref{fig:supp_real_synthetic_failures}:
\begin{itemize}
    \item \emph{Rewind}: the video is played forward up to a random frame, then backward to an earlier one. Progress follows the frames shown, so it rises and then falls.
    \item \emph{Instruction mismatch}: the instruction is paired with the video of another task that does not involve the same object. Progress is 0 on all frames.
    \item \emph{Early truncation}: the clip is sampled in the first half of the trajectory. Progress is unchanged and stops halfway.
\end{itemize}

\input{figs/supplementary/supp_real_synthetic_failures}

\subsection{Grounding labelling rules}
\label{sec:supp_grounding_labelling}

\noindent\textbf{Simulation subtasks.}
We use the subtask annotations released with the benchmarks~\cite{robocasa365,liu2023libero}, or their task decomposition when available.
Otherwise, the subtask timeline is built from the simulator events, with one grasp-and-release cycle per manipulated object.

\noindent\textbf{Real-world subtasks.}
For DROID~\cite{khazatsky2024droid} and RH20T~\cite{fang2024rh20t}, we use the subtask annotations of RoboInter~\cite{li2026robointer}.
For BridgeData~V2 and six Open X-Embodiment~\cite{open_x_embodiment_rt_x_2023} and RoboArena~\cite{atreya2025roboarena} splits, subtasks are derived from proprioception only, with deterministic rules and no vision or language model.
Each robot is first mapped to a common 7-D state (end-effector position, orientation and gripper opening) at about 5\,fps.
A parser turns the instruction into an ordered chain of actions: a pick-and-place grammar handles open instruction sets, and hand-written chains, checked against the observed gripper cycles, handle closed ones.
A grasp action (\eg, \emph{place}, \emph{open}, \emph{pour}) consumes one close-to-open gripper cycle and expands into \emph{approach} $\rightarrow$ \emph{grasp} $\rightarrow$ action, while a contact action (\eg, \emph{push}, \emph{press}) consumes no cycle and spans the active motion window.
If the number of detected cycles equals the number of grasp actions in the chain, the cycles are assigned to the actions in order: each approach ends at the gripper closure and each action at the release, and the segments are extended to cover the whole trajectory.
Otherwise, the episode is skipped rather than partially labelled.
Without object states, multi-object chains follow the order of the instruction.

\noindent\textbf{Simulation object boxes.}
Object boxes are computed from the segmentation render of each camera and frame, together with one gripper box per arm.
They follow the object \emph{intended} by the instruction for the current subtask, even when a wrong-object failure manipulates a distractor.

\noindent\textbf{Real-world object boxes.}
We keep the object boxes of RoboInter~\cite{li2026robointer} for DROID and RH20T.
For the other datasets, we run an automatic pipeline on each successful trajectory.
Qwen3-32B~\cite{yang2025qwen3technicalreport} extracts the manipulated object from the instruction,
SAM~3.1~\cite{carion2025sam3segmentconcepts} is prompted with this object phrase and tracks the
matching instances through the video, and RobotSeg~\cite{Mei_2026_CVPR_RobotSeg} tracks
the gripper.
When SAM~3.1 returns several candidate instances for the phrase, we keep the one
closest to the gripper.
We discard an object label if its box never overlaps the gripper box, if it is present in at most half of the frames, or if its area varies too much along the trajectory.
These filters, together with the objects that SAM 3.1 fails to detect, favor precision over coverage: only 21\% of the successful trajectories labelled by the pipeline keep an object box, and the others are simply not supervised by $\mathcal L_{\mathrm{obj}}$.

\subsection{OOD test set real-robot setup}
\label{sec:suppl_real_robot_setup}

\input{figs/supplementary/real_robot_setup}
\input{tables/supplementary/roboprogbench_composition}

\Cref{fig:suppl_real_robot_setup} shows the two real-robot setups of \ourdata-OOD and \cref{tab:roboprogbench_composition} its composition.
The real trajectories are recorded on an SO-100 and a UR5 arm, with human teleoperation and policy rollouts.
We complement with 90 trajectories over 7 tasks from REALM~\cite{sedlacek2025realm}, a simulator held out from training.

Annotators label 8 uniformly sampled frames of each trajectory with a progress value, an object box, and an action primitive.
The progress curve is interpolated linearly between the annotated frames.

%% file: tables/supplementary/supp_sim_events.tex
\begin{table}[t]
\centering
\caption{\textbf{Events detected from the simulator state.}
An object is at rest once it moves slower than 2\,cm/s for 5 frames.}
\label{tab:supp_sim_events}
\small
\begin{tabular}{@{}lp{0.68\linewidth}@{}}
\toprule
\textbf{Event} & \textbf{Condition} \\
\midrule
Grasp         & Object held by the closed gripper for 3 frames \\
Lift          & Object 3\,cm above its grasp height \\
Release       & No contact with the gripper for 3 frames \\
Placed        & Released object at rest, target predicate true \\
Dropped       & Released object at rest, more than 8\,cm below its release height \\
Outside target & Released object at rest, any other case \\
Missed grasp  & No grasp within 15 frames after the gripper closes \\
State reached & Task predicate true (\eg, door closed) \\
\bottomrule
\end{tabular}
\end{table}

%% file: tables/supplementary/supp_perturbations.tex
\begin{table*}[t]
\centering
\caption{\textbf{Failure modes and their progress labels.}
Trigger and intervention of each perturbation, simulator event that verifies the failure, and progress label after the failure.
The curves are qualitative examples; the actual curve depends on the subtasks that its failure undoes.}
\label{tab:supp_perturbations}
\small
\setlength{\tabcolsep}{4pt}
\newcommand{\progresscurve}[1]{\raisebox{\dimexpr-\height+1.8ex\relax}{\includegraphics[width=\linewidth]{figs/supplementary/supp_sim_progress_#1.pdf}}}
\begin{tabular}{@{}p{0.09\textwidth}p{0.25\textwidth}p{0.15\textwidth}p{0.20\textwidth}p{0.20\textwidth}@{}}
\toprule
\textbf{Failure mode} & \textbf{Trigger and intervention} & \textbf{Verified by} & \textbf{Progress after the failure} & \textbf{Progress label} \\
\midrule
Slip &
At 30--60\% of the transport, the gripper opens. The arm keeps following the recorded motion. &
The object is dropped or comes to rest outside the target. &
Decreases to undo the subtasks lost with the drop. If the object ends up close to the target location, only the placement subtask credit is undone. &
\progresscurve{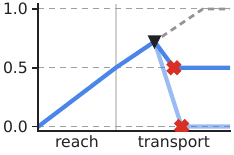} \\
\addlinespace
Imprecise grasp &
From 30 steps before the gripper closes, the end effector follows the reference path shifted sideways by 5--8\,cm. The recorded actions then resume. &
The gripper closes on nothing, or the object is lost before it is lifted. &
Constant while the gripper stays at the object, then falls to the value at the start of the reach as the gripper moves away. &
\progresscurve{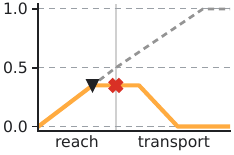} \\
\addlinespace
Wrong placement &
At 10--30\% of the transport, the object is carried to a location at least 30\,cm from the target and released. The arm then retreats and holds still. &
The object comes to rest outside the target. &
Falls to the value reached at the grasp. &
\progresscurve{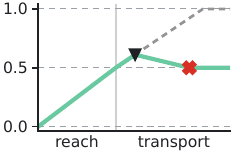} \\
\addlinespace
Wrong state &
The last state-changing subtask (\eg closing a door) is stopped at 40--70\% of the way to its goal state. The arm then holds still. &
The goal state is never reached. &
Constant. &
\progresscurve{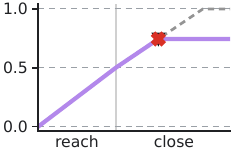} \\
\addlinespace
Wrong object &
From 40 steps before the gripper closes, the arm is redirected to a graspable distractor within 60\,cm. The recorded transport then resumes. &
The distractor is grasped. &
Falls to the value at the start of the reach: the reach was for the wrong object. &
\progresscurve{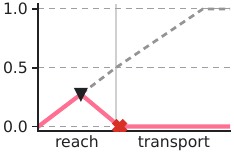} \\
\bottomrule
\end{tabular}\\[2pt]
\includegraphics[width=0.6\textwidth]{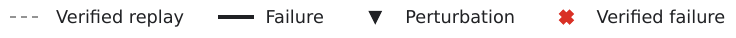}
\end{table*}

%% file: figs/supplementary/supp_sim_failure_stats.tex
\begin{figure}[t]
    \centering
    \includegraphics[width=\columnwidth]{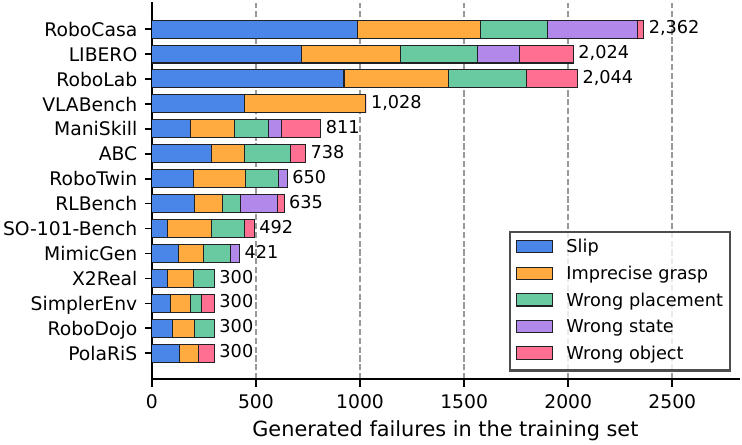}
    \caption{\textbf{Generated failures of the training set} per environment and failure mode. Imprecise pushes and pulls are counted with imprecise grasps.
    }
    \label{fig:supp_sim_failure_stats}
\end{figure}

%% file: figs/supplementary/supp_real_synthetic_failures.tex
\begin{figure}[t]
    \centering
    \includegraphics[width=\linewidth]{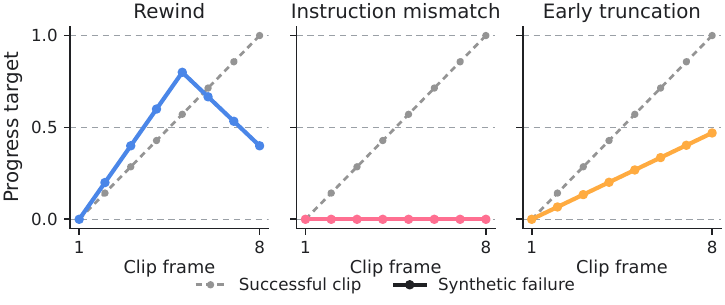}
    \caption{\textbf{Synthetic failures of the data sampler.}
    Schematic progress targets of the three synthetic failures built from a successful trajectory, on an 8-frame clip.
    }
    \label{fig:supp_real_synthetic_failures}
\end{figure}

%% file: figs/supplementary/real_robot_setup.tex
\begin{figure}[!h]
  \centering
  \includegraphics[width=\linewidth]{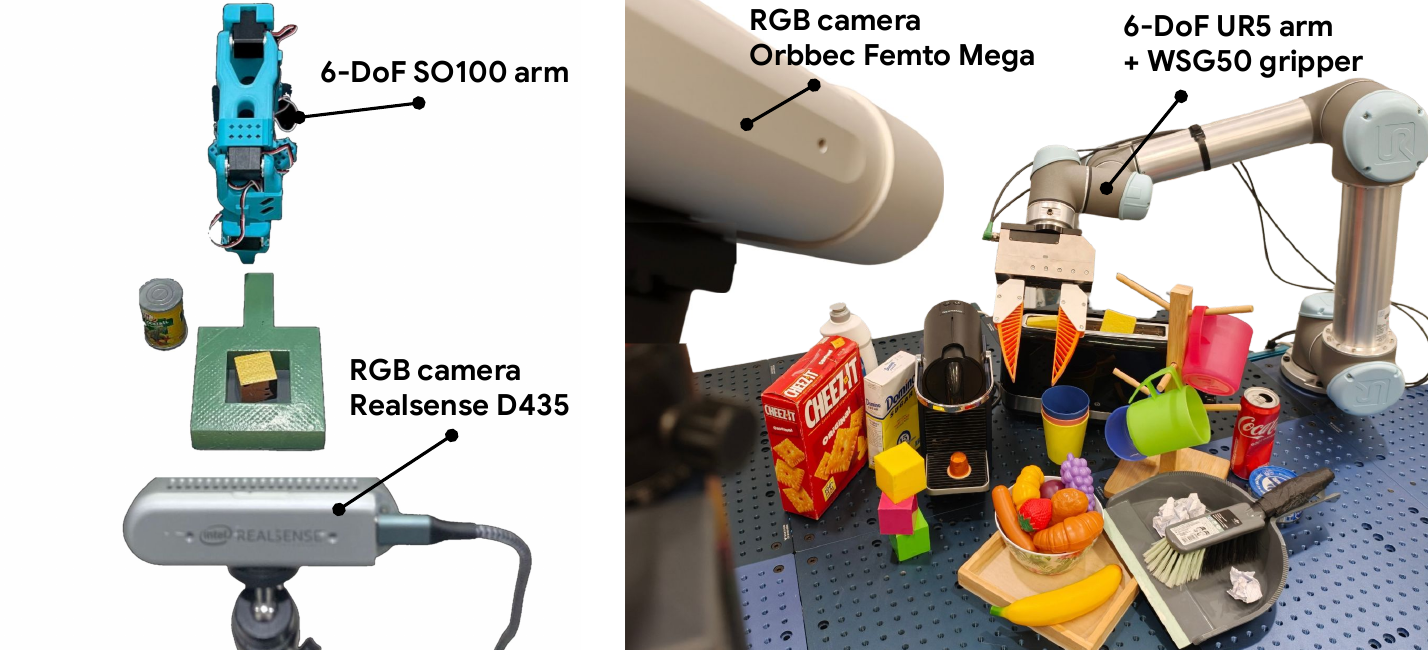}
  \caption{\textbf{Real-robot setups} (UR5 and SO-100) used for \ourdata{}-OOD and AFBC.}
  \label{fig:suppl_real_robot_setup}
\end{figure}

%% file: tables/supplementary/roboprogbench_composition.tex
\begin{table}[t]
\centering
\caption{\textbf{Composition of \ourdata{}-OOD.}}
\label{tab:roboprogbench_composition}
\begin{tabular}{llr}
\toprule
\textbf{Embodiment} & \textbf{Source} & \textbf{\# Tasks} \\
\midrule
SO-100 & Real               & 2 \\
UR5    & Real               & 8 \\
Franka & REALM (real2sim)   & 7 \\
\midrule
\textbf{Total} & 2 real, 1 real2sim & 17 \\
\bottomrule
\end{tabular}
\end{table}

%% file: sec/supplementary/X_suppl_downstream.tex
%%%%%%%%%%%%%%%%%%%%%%%%%%%%%%%%%%%%%%%%%%%%%%%%%%%%%%%%%%%%%%%%%%%%%%%%
\section{Downstream evaluation details}
\label{sec:supp_downstream}
%%%%%%%%%%%%%%%%%%%%%%%%%%%%%%%%%%%%%%%%%%%%%%%%%%%%%%%%%%%%%%%%%%%%%%%%

This section details the protocols of the four evaluations of \cref{sec:result}.
All evaluations use the same \ourmodel checkpoints, selected on held-out validation splits of the training sources only (\cref{sec:supp_training_details}); no evaluation set is used for model selection.

\subsection{OOD progress estimation details}
\label{sec:supp_ood_progress}

\noindent\textbf{Inference protocol.}
The model receives 8 evenly spaced frames of each test trajectory, including the first and the last one, from a single camera, and scores the whole trajectory in a single forward pass.
We use neither sliding windows nor test-time augmentation.
The predicted progress $\hat p_t$ of a frame is the expectation of the progress distribution over the bin centers (\cref{sec:supp_progress_success_head}).
Object boxes are predicted by the model itself and are never given as input.

\noindent\textbf{Benchmarks.}
\emph{RBM-EVAL-OOD}~\cite{liang2026robometer} contains 571 trajectories from 6 robot setups unseen during training, each labeled as successful, suboptimal or failed.
\emph{ManiRewardBench}~\cite{chen2026topreward} contains 653 trajectories with binary outcomes, 492 successes and 161 failures.
\emph{\ourdata-OOD} is described in \cref{sec:dataset_ood,sec:suppl_real_robot_setup}.

\noindent\textbf{Kendall's $\tau_a$.}
The quality labels are ordered as failed $<$ suboptimal $<$ successful.
For each task, we form all tuples that contain one trajectory per quality label, compute $\tau_a$ between the quality order and the progress predicted at the last frame of each trajectory, and average over the tuples, then over tasks.

\noindent\textbf{VOC.}
On RBM-EVAL-OOD and ManiRewardBench, VOC is the Pearson correlation between the 8 predicted progress values and time, averaged over the successful trajectories.

\noindent\textbf{VOC$^{*}$ and PTA.}
Both metrics are computed on the trajectories of \ourdata-OOD, whose annotated progress curve is read at the 8 input frames.
A step between two consecutive frames is \emph{increasing} or \emph{decreasing} according to the sign of the annotated progress difference. Flat steps are not measured.
For VOC$^{*}$, the annotated curve is split into linear pieces, and the score of a piece is the Pearson correlation between time and the predicted progress over its frames.
VOC$^{+}$ and VOC$^{-}$ average the scores of the increasing and the decreasing pieces, respectively, and
\begin{equation}
    \text{VOC}^{*} = \tfrac{1}{2}\left(\text{VOC}^{+} - \text{VOC}^{-}\right).
\end{equation}
For PTA, a predicted step is correct when the predicted progress difference has the sign of the annotated one.
The accuracies on increasing and decreasing steps are computed separately and then averaged.

\noindent\textbf{Baselines.}
All baselines are evaluated with their released checkpoints, on the same 8 frames per trajectory and with the same metric code as \ourmodel.
Their outputs are mapped to a progress value in $[0,1]$ as follows.
\begin{itemize}
    \item \emph{Robometer}~\cite{liang2026robometer}: We use its progress head following the released codebase.
    \item \emph{RoboReward}~\cite{lee2026roboreward} outputs an end-of-episode score $s\in\{1,\dots,5\}$, mapped to $(s-1)/4$. For per-frame metrics, it scores 5 prefixes of the trajectory.
    \item \emph{Robo-Dopamine 2.0}~\cite{xu2026robodopamine20historyconditionedoodaware} is run in its forward mode, without goal image, and outputs a completion percentage.
    \item \emph{SOLE-R1}~\cite{schroeder2026soler1} is queried once per frame with the first, previous and current frames and its own previous answer, and outputs a completion percentage.
    \item \emph{RynnValue}~\cite{huang2026rynnvalue} predicts a remaining time $t_i$ per frame, converted into $1-t_i/\max_j t_j$.
    \item \emph{NimCritic}~\cite{xu2026nimcritic} is run with the sliding-window rollout of its authors.
    \item \emph{VLAC}~\cite{zhai2025vlac} predicts pairwise progress differences, which are integrated over the trajectory.
    \item \emph{GVL}~\cite{ma2025gvl} receives the 8 shuffled frames, with the first frame given as the initial scene, and returns a completion percentage per frame.
    \item \emph{TOPReward}~\cite{chen2026topreward} scores 8 prefixes with the log-probability of the answer ``True'', min-max normalized over the trajectory.
\end{itemize}

\subsection{Failure detection details}
\label{sec:supp_failure_detection}

\noindent\textbf{Datasets.}
For RoboFAC~\cite{ye2025robofac}, we use all the real-world videos of the released dataset: 602 episodes of an SO-100 arm, each recorded by two cameras and scored as two single-view videos, for a total of 244 successful and 960 failed executions. We skip the ManiSkill test subsplit of RoboFAC as it would overlap with the training data of RoboProgBench.
For ViFailBack~\cite{zeng2025diagnose}, we use the top camera view of all annotated episodes, 657 successes and 4{,}545 failures.

\noindent\textbf{Decision rule.}
Each video is scored as in \cref{sec:supp_ood_progress}.
An execution is predicted successful when both heads agree at the last frame: the predicted progress exceeds $0.9$ and the success probability exceeds $0.5$.
The two thresholds are the same for both datasets and for all models.
Robometer~\cite{liang2026robometer} has a success head and uses the same rule, and baselines without a success head use the progress threshold alone.
Guardian~\cite{pacaud2027guardian} is a VLM trained for failure detection: following its protocol, it receives the instruction with the first and last frames, and directly answers whether the execution succeeded.

\noindent\textbf{Metrics.}
Success is the positive class.
Balanced accuracy is the mean of the true positive rate (TPR) and the true negative rate.
As both datasets are imbalanced, with up to seven failures per success, we report a class-balanced F1.

\subsection{Online RL details}
\label{sec:supp_online_rl}

\input{tables/supplementary/supp_online_rl_tasks}

\noindent\textbf{Tasks.}
We use 10 tasks of LIBERO-90~\cite{liu2023libero}, listed in \cref{tab:supp_online_rl_tasks}, that are outside the training data of RoboProgress and Robometer.
Robometer~\cite{liang2026robometer} is trained on the four other LIBERO suites only, so these tasks are unseen by both reward models.

\noindent\textbf{Base policy.}
The base policy is the $\pi_0$ checkpoint released by openpi~\cite{black2024pi_0} for LIBERO, fine-tuned on the Spatial, Object, Goal and 10 suites.
For each evaluation task, we fine-tune it for 1{,}000 steps on the first demonstration of the task.
The policy takes the third-person and wrist images and the proprioceptive state, and predicts chunks of 50 actions, of which the first 20 are executed open loop.

\noindent\textbf{DSRL.}
DSRL~\cite{wagenmaker2025steering} keeps $\pi_0$ frozen and trains a soft actor-critic agent in its latent-noise space: for each chunk, the actor outputs the noise vector from which $\pi_0$ denoises the chunk.
One transition corresponds to one chunk.
\Cref{tab:supp_dsrl_hparams} lists the hyperparameters, which are identical for all tasks and rewards.
Each run uses a single environment and 100k control steps, \ie, about 5k chunks.

\input{tables/supplementary/supp_dsrl_hparams}

\noindent\textbf{Learned reward.}
The reward model only sees the third-person camera.
At the end of each chunk, it scores the episode so far, subsampled to 8 evenly spaced frames, and returns the progress $\hat p$ and the success probability of the last frame.
The reward of a chunk combines a predicted sparse reward with potential-based shaping, with the predicted progress as the potential:
\begin{equation}
    r = r_{\mathrm{sparse}} + \gamma\,\hat p' - \hat p,
    \label{eq:supp_online_rl_reward}
\end{equation}
where $\hat p$ and $\hat p'$ are the progress predicted before and after the chunk, and $\gamma$ is the discount of a chunk.
The sparse term $r_{\mathrm{sparse}}$ is $0$ when the reward model predicts a success, with the rule of \cref{sec:supp_failure_detection}, and $-1$ otherwise.
Both reward models use \cref{eq:supp_online_rl_reward}.
The ground-truth sparse baseline replaces it with $-1$ per chunk and $0$ on the chunk in which the simulator detects the success.

\noindent\textbf{Evaluation.}
At the end of training, the deterministic actor is evaluated on 50 episodes with random initial object placements, and success is given by the simulator.
For each task, we compute the interquartile mean (IQM)~\cite{agarwal2022deepreinforcementlearningedge} of the success rates over seeds, and \cref{fig:eval_onlineRL_LIBERO} reports the mean of the 10 per-task IQMs, with 95\% bootstrap confidence intervals obtained by resampling the seeds within each task.
\Cref{tab:supp_online_rl_tasks} gives the per-task results.

\subsection{Advantage-filtered behavior cloning details}
\label{sec:supp_afbc}

\noindent\textbf{Robot and data.}
We use the UR5 setup of \cref{fig:suppl_real_robot_setup}: a 6-DoF arm with a parallel gripper and a single third-person RGB camera, controlled at 15\,Hz in joint space.
The three evaluation tasks are \emph{arrange the three fruits in the plates}, \emph{hang the mug} and \emph{toasts in the toaster}.
Each task has 50 teleoperated expert demonstrations.
150 mixed-quality rollouts are recorded on these tasks.

\noindent\textbf{Dense progress labels.}
Each reward model labels each rollout causally, from the camera and the instruction given to the policy.
Every second, the model receives the rollout from its first frame to the current one, subsampled to 8 evenly spaced frames, and we keep the progress predicted at the last frame.
The progress $p_t$ of every frame is then obtained by linear interpolation between these values.
We use the released Robometer-4B checkpoint~\cite{liang2026robometer}, and neither reward model is fine-tuned for this experiment.

\noindent\textbf{Advantage filtering.}
The policy predicts chunks of 50 actions, \ie, 3.3 seconds, and every frame of a rollout starts one training chunk.
The advantage of the chunk starting at frame $t$ of a rollout of $T$ frames is
\begin{equation}
    A_t = p_{\min(t+50,\,T)} - p_t ,
\end{equation}
\ie, the progress predicted to be gained while the chunk is executed.
For each task, we keep the 35\% of the chunks with the highest advantage over all its rollouts, successes and failures together, so that both reward models select the same amount of data.

\noindent\textbf{Policy training.}
We fine-tune all the weights of $\pi_{0.5}$~\cite{intelligence2025pi05} from its base checkpoint with the LeRobot~\cite{cadene2026lerobot} implementation, for 30k steps with an effective batch size of 64.
A single multi-task policy is trained per method.
Training samples are drawn uniformly among all the frames of the expert demonstrations and the kept frames of the rollouts, so that about 30\% of the samples come from rollouts.
The expert-only baseline uses the same recipe on the demonstrations alone.

\noindent\textbf{Evaluation.}
Each policy is evaluated on 20 episodes per task, with object placements randomized between episodes and identical conditions for the three methods.

%% file: tables/supplementary/supp_online_rl_tasks.tex
\begin{table*}[t]
\centering
\small
\setlength{\tabcolsep}{3.5pt}
\caption{\textbf{Online RL tasks and per-task results.} LIBERO-90 task index, instruction, and IQM over seeds of the final success rate (\%, 50 episodes per seed) for the one demo warm-started $\pi_0$ policy and after DSRL with each reward.}
\label{tab:supp_online_rl_tasks}
\begin{tabular}{@{}rlcccc@{}}
\toprule
ID & Instruction & $\pi_0$ & GT sparse & Robometer-4B & \ourmodel{}-4B \\
\midrule
1  & close the top drawer of the cabinet and put the black bowl on top of it & 5.0  & 61.3 & 59.7 & \textbf{63.7} \\
2  & put the black bowl in the top drawer of the cabinet                     & 90.0 & 90.0 & 95.3 & \textbf{97.3} \\
5  & put the chocolate pudding in the top drawer of the cabinet and close it & 34.0 & 63.3 & 74.7 & \textbf{85.0} \\
6  & open the bottom drawer of the cabinet                                   & 21.3 & 67.7 & 81.3 & \textbf{95.3} \\
10 & put the black bowl on top of the cabinet                                & 91.3 & 81.0 & 91.3 & \textbf{92.7} \\
14 & put the middle black bowl on the plate                                  & 37.3 & \textbf{82.7} & 80.7 & 81.0 \\
16 & stack the black bowl at the front on the black bowl in the middle       & 15.3 & 70.0 & 51.3 & \textbf{72.7} \\
17 & stack the middle black bowl on the back black bowl                      & 32.0 & 45.7 & 53.0 & \textbf{55.3} \\
19 & put the moka pot on the stove                                           & 41.3 & 66.3 & 77.0 & \textbf{79.7} \\
23 & close the bottom drawer of the cabinet and open the top drawer          & 2.7  & 3.3  & 0.7  & \textbf{9.3} \\
\midrule
   & Mean                                                                       & 37.0 {\tiny [35.8, 39.4]} & 63.1 {\tiny [58.5, 66.0]} & 66.5 {\tiny [60.9, 71.3]} & \textbf{73.2} {\tiny [68.8, 75.7]} \\
\bottomrule
\end{tabular}
\end{table*}

%% file: tables/supplementary/supp_dsrl_hparams.tex
\begin{table}[t]
\centering
\small
\setlength{\tabcolsep}{4pt}
\caption{\textbf{Hyperparameters of the online RL experiments.}}
\label{tab:supp_dsrl_hparams}
\begin{tabular}{@{}ll@{}}
\toprule
Hyperparameter & Value \\
\midrule
\multicolumn{2}{@{}l}{\emph{Base policy ($\pi_0$)}} \\
Action chunk & 50 predicted, 20 executed \\
Denoising steps & 10 \\
Episode length & $\leq 400$ control steps \\
\midrule
\multicolumn{2}{@{}l}{\emph{Soft actor-critic in the noise space}} \\
Action & 32-d noise in $[-1,1]$ \\
Actor & MLP (512, 512) \\
Critics & 5 MLPs (768, 512, 256) \\
Critic target & mean of 2 random critics \\
Discount & $0.999$ per step, $\gamma=0.999^{20}$ \\
Actor / critic learning rate & $10^{-4}$ / $3\times10^{-4}$ \\
Entropy coefficient & learned, target $-16$ \\
Batch size & 128 \\
Critic updates per chunk & 25 \\
Target update rate & 0.005 \\
Random exploration & first 500 control steps \\
Training budget & 100k control steps \\
\midrule
\multicolumn{2}{@{}l}{\emph{Learned reward}} \\
Input & third-person view, 8 frames \\
Success rule & $\hat p>0.9$ and $\sigma(\hat s)>0.5$ \\
\midrule
\multicolumn{2}{@{}l}{\emph{Evaluation}} \\
Episodes & 50 per task and seed \\
Actor & deterministic \\
\bottomrule
\end{tabular}
\end{table}

%% file: sec/supplementary/X_suppl_qualitative.tex
%%%%%%%%%%%%%%%%%%%%%%%%%%%%%%%%%%%%%%%%%%%%%%%%%%%%%%%%%%%%%%%%%%%%%%%%
\section{Qualitative visualizations}
\label{sec:supp_qualitative}
%%%%%%%%%%%%%%%%%%%%%%%%%%%%%%%%%%%%%%%%%%%%%%%%%%%%%%%%%%%%%%%%%%%%%%%%

\subsection{\ourdata{} training samples}
\label{sec:supp_training_samples}

\Cref{fig:supp_training_samples_1,fig:supp_training_samples_2} show simulated training trajectories of \ourdata with their annotations, across different environments, and failure modes.

\input{figs/supplementary/supp_training_samples}

\subsection{Predictions of \ourmodel{} }
\label{sec:supp_success_cases}

\Cref{fig:supp_qualitative_success} shows rollouts of the three out-of-distribution benchmarks with the progress predicted by \ourmodel, Robometer-4B and RynnValue-4B.

\input{figs/supplementary/supp_qualitative_success}

\subsection{Failure cases}
\label{sec:supp_failure_cases}

\Cref{fig:supp_qualitative_failure} shows two rollouts on which \ourmodel predicts incorrect progress.
In the first row, the robot misses its first grasp of the cube, which \ourmodel correctly penalizes with a drop in predicted progress.
After a successful second grasp, however, the robot releases the cube a few centimetres off the target, on the rim of the green square, yet \ourmodel predicts near-complete progress.
This motivates synthesizing more such near-misses in the wrong-placement failure mode of \ourdata.
In the second row, the robot grasps the towel and starts folding it, but ends up crumpling it instead of folding it in half.
\ourmodel nonetheless predicts steadily increasing progress, rewarding the folding motion rather than its outcome.
This motivates adding deformable objects to our simulation data pipeline.
Notably, Robometer-4B makes the same errors on both rollouts, suggesting that these cases remain challenging for current progress estimators.

\input{figs/supplementary/supp_qualitative_failure}

%% file: figs/supplementary/supp_training_samples.tex
\begin{figure*}[tp]
    \centering
    \includegraphics[width=\textwidth]{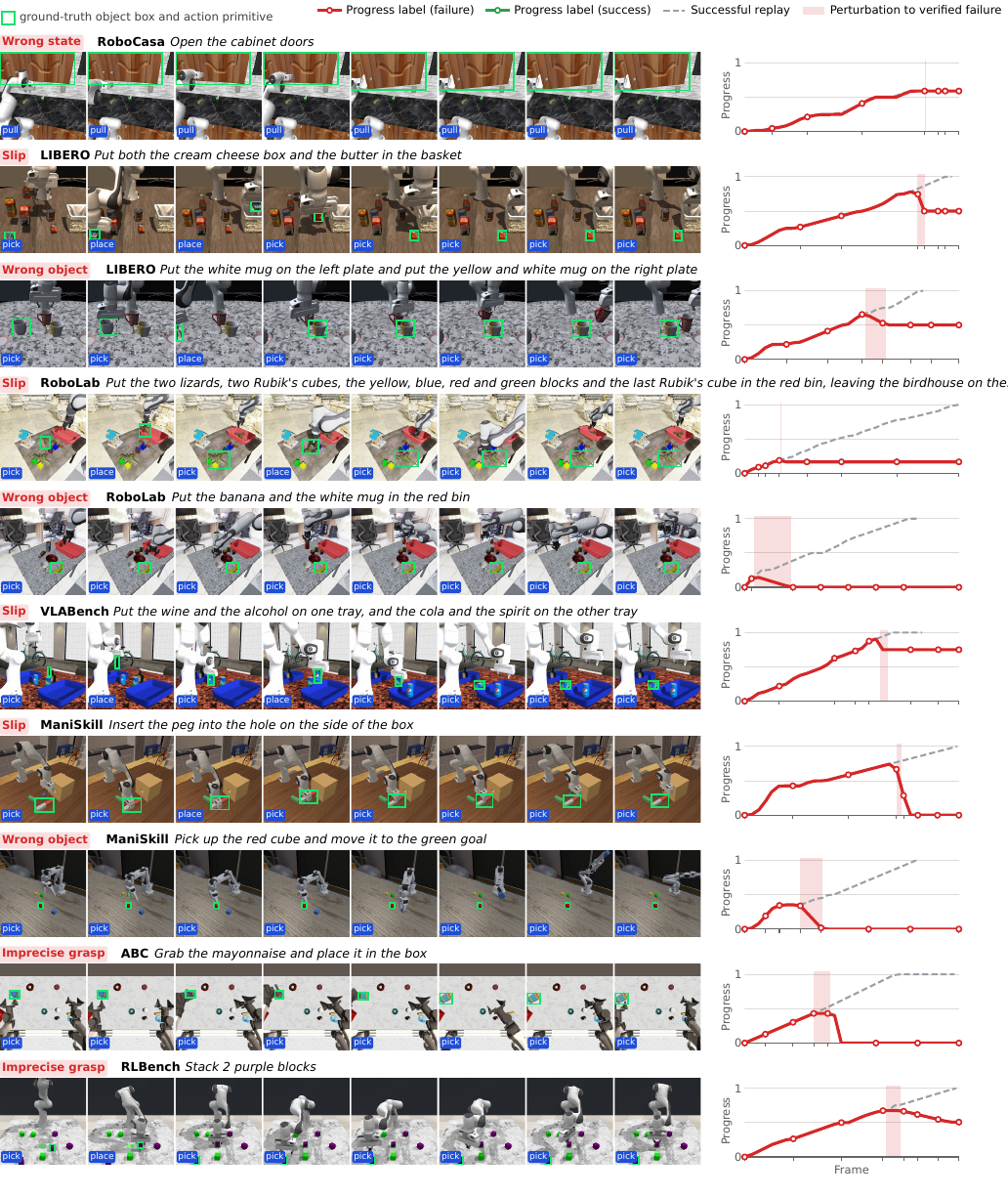}
    \caption{\textbf{Simulated training samples of \ourdata.} Each row shows 8 frames with the ground-truth object box and action primitive, and the progress label. Dashed curve: successful replay; shaded span: from the perturbation to the verified failure.}
    \label{fig:supp_training_samples_1}
\end{figure*}

\begin{figure*}[tp]
    \centering
    \includegraphics[width=\textwidth]{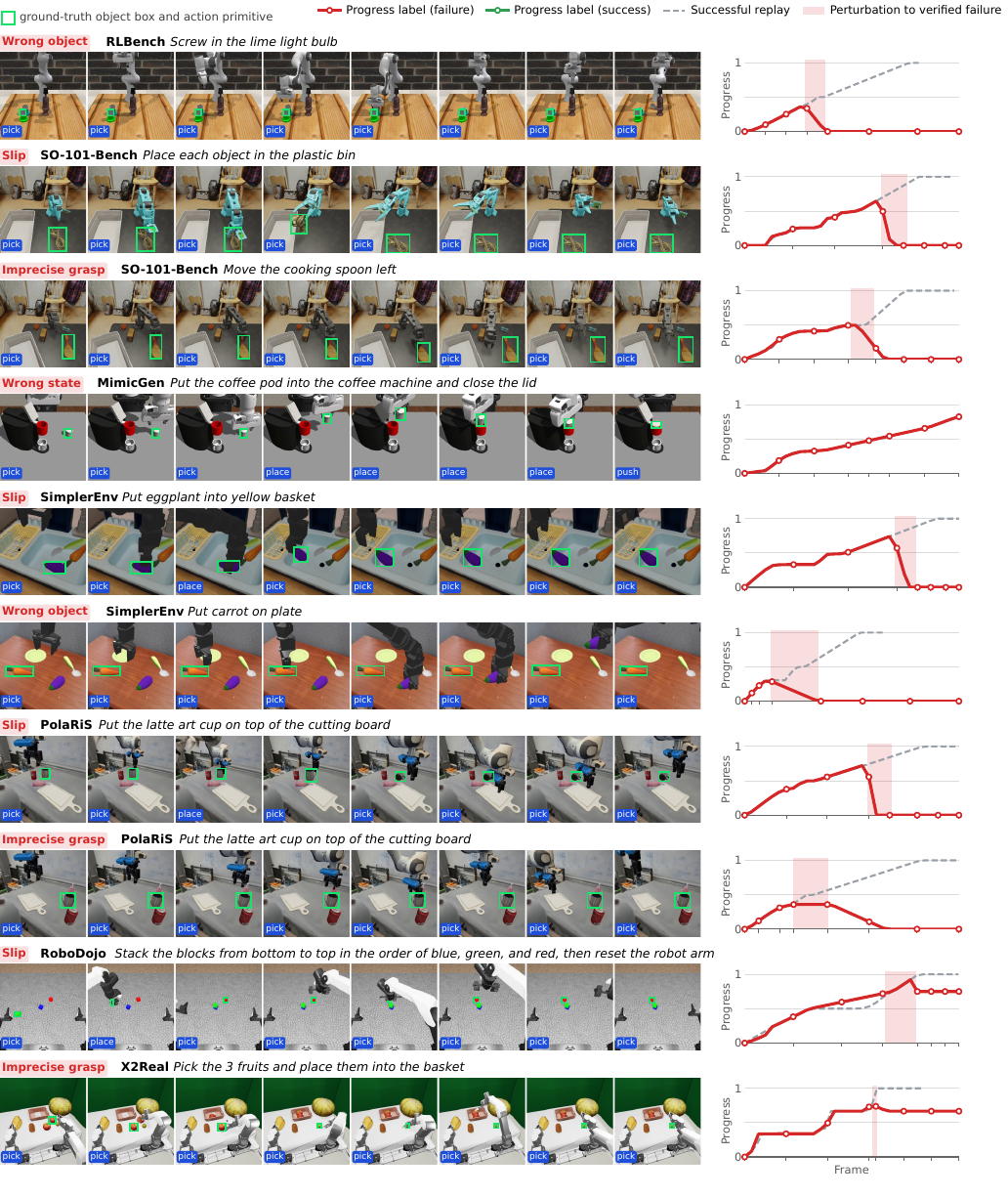}
    \caption{\textbf{Simulated training samples of \ourdata, continued.} Same layout as \cref{fig:supp_training_samples_1}.}
    \label{fig:supp_training_samples_2}
\end{figure*}

%% file: figs/supplementary/supp_qualitative_success.tex
\begin{figure*}[t]
    \centering
    \includegraphics[width=\textwidth]{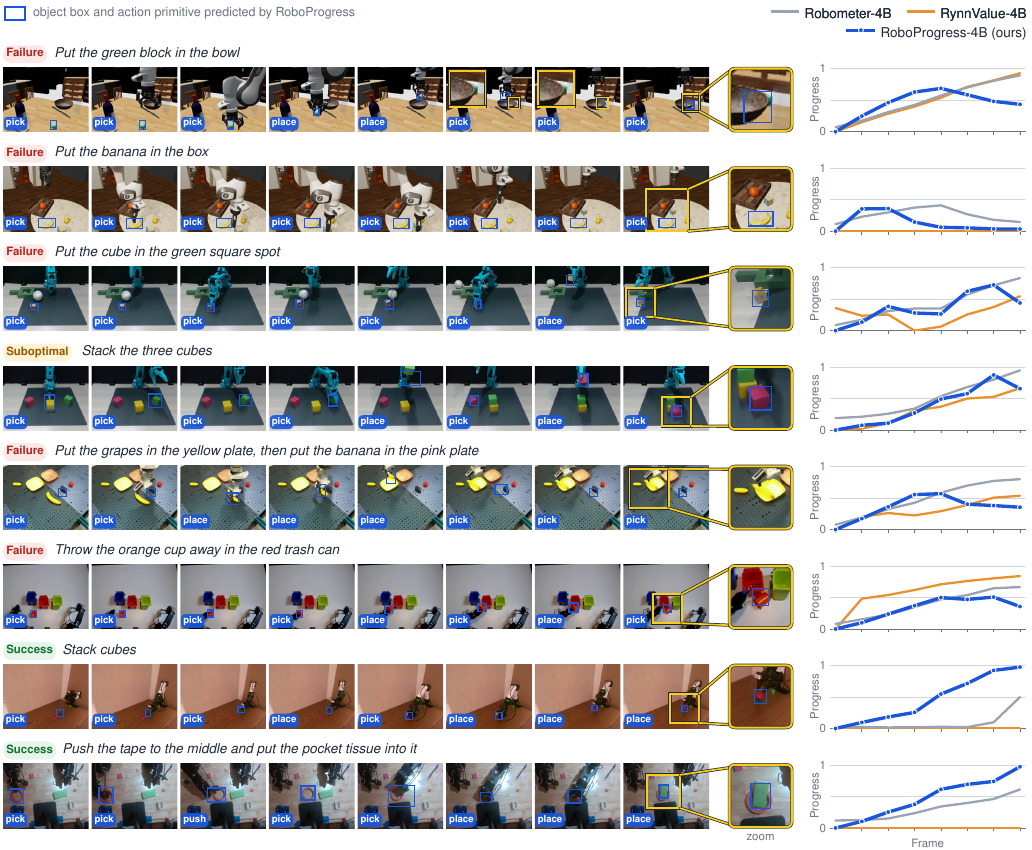}
    \caption{\textbf{Qualitative visualizations of \ourmodel predictions.}}
    \label{fig:supp_qualitative_success}
\end{figure*}

%% file: figs/supplementary/supp_qualitative_failure.tex
\begin{figure*}[t]
    \centering
    \includegraphics[width=\textwidth]{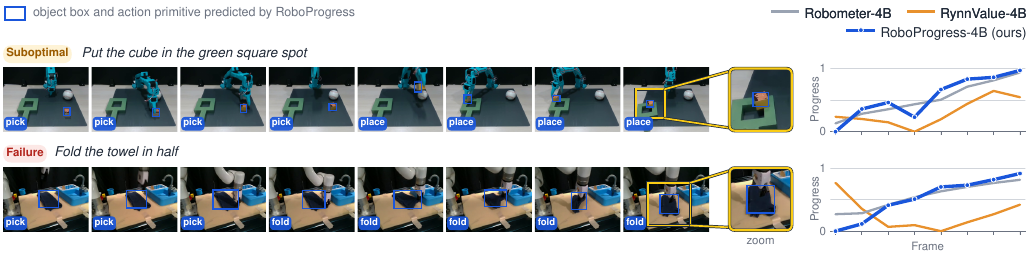}
    \caption{\textbf{Failure cases} where \ourmodel does not predict the correct values.}
    \label{fig:supp_qualitative_failure}
\end{figure*}

%% file: main.bib
@article{tang2025deeprlrobots,
  title={Deep reinforcement learning for robotics: A survey of real-world successes},
  author={Tang, Chen and Abbatematteo, Ben and Hu, Jiaheng and Chandra, Rohan and Mart{\'\i}n-Mart{\'\i}n, Roberto and Stone, Peter},
  journal={Annual Review of Control, Robotics, and Autonomous Systems},
  year={2025},
  publisher={Annual Reviews}
}

@article{li2025roboticil,
  title={Robotic manipulation via imitation learning: Taxonomy, evolution, benchmark, and challenges},
  author={Li, Zezeng and Chapin, Alexandre and Xiang, Enda and Yang, Rui and Machado, Bruno and Lei, Na and Dellandrea, Emmanuel and Huang, Di and Chen, Liming},
  journal={arXiv preprint arXiv:2508.17449},
  year={2025}
}

@inproceedings{tian2026positionreward,
  title={Position: Good embodied reward models need bad behavior data},
  author={Tian, Ran and Wu, Yilin and Bajcsy, Andrea},
  booktitle={ICML},
  year={2026}
}

@inproceedings{shan2026rd,
  title={{RD-HRL}: Generating Reliable Sub-Goals for Long-Horizon Sparse-Reward Tasks},
  author={Shan, Yixiang and Liu, Haipeng and Long, Ting and Chang, Yi},
  booktitle={ICLR},
  year={2026}
}

@inproceedings{kumar2023graph,
  title={Graph inverse reinforcement learning from diverse videos},
  author={Kumar, Sateesh and Zamora, Jonathan and Hansen, Nicklas and Jangir, Rishabh and Wang, Xiaolong},
  booktitle={CoRL},
  year={2022},
}

@inproceedings{chen2021learning,
  title={Learning generalizable robotic reward functions from "in-the-wild" human videos},
  author={Chen, Annie S and Nair, Suraj and Finn, Chelsea},
  booktitle={RSS},
  year={2021}
}

@inproceedings{radford2021clip,
  title={Learning transferable visual models from natural language supervision},
  author={Radford, Alec and Kim, Jong Wook and Hallacy, Chris and Ramesh, Aditya and Goh, Gabriel and Agarwal, Sandhini and Sastry, Girish and Askell, Amanda and Mishkin, Pamela and Clark, Jack and others},
  booktitle={ICML},
  year={2021}
}

@inproceedings{ng2000algorithms,
  title={Algorithms for Inverse Reinforcement Learning},
  author={Ng, Andrew and Russell, Stuart},
  year={2000},
  booktitle={ICML}
}

@inproceedings{abbeel2004apprenticeship,
  title={Apprenticeship Learning via Inverse Reinforcement Learning},
  author={Abbeel, Pieter and Ng, Andrew},
  year={2004},
  booktitle={ICML}
}

@inproceedings{ziebart2008maximum,
  title={Maximum Entropy Inverse Reinforcement Learning},
  author={Ziebart, Brian and Maas, Andrew and Bagnell, Andrew and Dey, Anind},
  year={2008},
  booktitle={AAAI}
}

@inproceedings{finn2016guided,
  title={Guided Cost Learning: Deep Inverse Optimal Control via Policy Optimization},
  author={Finn, Chelsea and Levine, Sergey and Abbeel, Pieter},
  year={2016},
  booktitle={ICML}
}

@inproceedings{ho2016gail,
  title={Generative Adversarial Imitation Learning},
  author={Ho, Jonathan and Ermon, Stefano},
  year={2016},
  booktitle={NeurIPS}
}

@inproceedings{fu2018learning,
  title={Learning Robust Rewards with Adversarial Inverse Reinforcement Learning},
  author={Fu, Justin and Luo, Katie and Levine, Sergey},
  year={2018},
  booktitle={ICLR}
}

@inproceedings{christiano2017deep,
  title={Deep Reinforcement Learning from Human Preferences},
  author={Christiano, Paul and Leike, Jan and Brown, Tom and Martic, Miljan and Legg, Shane and Amodei, Dario},
  year={2017},
  booktitle={NeurIPS}
}

@inproceedings{wang2024rlvlmf,
  title={{RL}-{VLM}-{F}: Reinforcement Learning from Vision Language Foundation Model Feedback},
  author={Wang, Yufei and Sun, Zhanyi and Zhang, Jesse and Xian, Zhou and Biyik, Erdem and Held, David and Erickson, Zackory},
  year={2024},
  booktitle={ICML}
}

@article{bai2025qwen3vl,
  title={Qwen3-{VL} technical report},
  author={Bai, Shuai and Cai, Yuxuan and Chen, Ruizhe and Chen, Keqin and Chen, Xionghui and Cheng, Zesen and Deng, Lianghao and Ding, Wei and Gao, Chang and Ge, Chunjiang and others},
  journal={arXiv preprint arXiv:2511.21631},
  year={2025}
}

@article{comanici2025gemini,
  title={Gemini 2.5: Pushing the frontier with advanced reasoning, multimodality, long context, and next generation agentic capabilities},
  author={Comanici, Gheorghe and Bieber, Eric and Schaekermann, Mike and Pasupat, Ice and Sachdeva, Noveen and Dhillon, Inderjit and Blistein, Marcel and Ram, Ori and Zhang, Dan and Rosen, Evan and others},
  journal={arXiv preprint arXiv:2507.06261},
  year={2025}
}

@article{li2026robointer,
  title={{RoboInter}: A holistic intermediate representation suite towards robotic manipulation},
  author={Li, Hao and Wang, Ziqin and Ding, Zi-han and Yang, Shuai and Chen, Yilun and Tian, Yang and Hu, Xiaolin and Wang, Tai and Lin, Dahua and Zhao, Feng and others},
  journal={ICLR},
  year={2026}
}

@article{ye2025robofac,
  title={{RoboFAC}: A comprehensive framework for robotic failure analysis and correction},
  author={Ye, Zewei and Lu, Weifeng and Ye, Minghao and Lin, Tao and Yang, Shuo and Yan, Junchi and Zhao, Bo},
  journal={arXiv preprint arXiv:2505.12224},
  year={2025}
}

@article{ghosh2025prefvlm,
  title={Preference {VLM}: Leveraging {VLM}s for Scalable Preference-Based Reinforcement Learning},
  author={Ghosh, Udita and Raychaudhuri, Dripta and Li, Jiachen and Karydis, Konstantinos and Roy-Chowdhury, Amit},
  journal={arXiv preprint arXiv:2502.01616},
  year={2025}
}

@inproceedings{zhang2024grape,
  title={{GRAPE}: Generalizing Robot Policy via Preference Alignment},
  author={Zhang, Zijian and Zheng, Kaiyuan and Chen, Zhaorun and Jang, Joel and Li, Yi and Han, Siwei and Wang, Chaoqi and Ding, Mingyu and Fox, Dieter and Yao, Huaxiu},
  year={2026},
  booktitle={ICRA}
}

@inproceedings{ye2023rlfp,
  title={Reinforcement Learning with Foundation Priors: Let the Embodied Agent Efficiently Learn on Its Own},
  author={Ye, Weirui and Zhang, Yunsheng and Weng, Haoyang and Gu, Xianfan and Wang, Shengjie and Zhang, Tong and Wang, Mengchen and Abbeel, Pieter and Gao, Yang},
  year={2024},
  booktitle={CoRL}
}

@inproceedings{sontakke2023roboclip,
  title={{RoboCLIP}: One Demonstration is Enough to Learn Robot Policies},
  author={Sontakke, Sumedh and Zhang, Jesse and Arnold, Sebastien and Pertsch, Karl and Biyik, Erdem and Sadigh, Dorsa and Finn, Chelsea and Itti, Laurent},
  year={2023},
  booktitle={NeurIPS}
}

@inproceedings{ma2023liv,
  title={{LIV}: Language-Image Representations and Rewards for Robotic Control},
  author={Ma, Yecheng Jason and Kumar, Vikash and Zhang, Amy and Bastani, Osbert and Jayaraman, Dinesh},
  year={2023},
  booktitle={ICML}
}

@inproceedings{du2023success,
  title={Vision-Language Models as Success Detectors},
  author={Du, Yuqing and Konyushkova, Ksenia and Denil, Misha and Raju, Akhil and Landon, Jessica and Hill, Felix and de Freitas, Nando and Cabi, Serkan},
  year={2023},
  booktitle={CoLLAs}
}

@inproceedings{luo2024robot_success,
  title={Vision-Language Models for Robot Success Detection},
  author={Luo, Fiona},
  year={2024},
  booktitle={AAAI}
}

@inproceedings{fu2024furl,
  title={{FuRL}: Visual-Language Models as Fuzzy Rewards for Reinforcement Learning},
  author={Fu, Yuwei and Zhang, Haichao and Wu, Di and Xu, Wei and Boulet, Benoit},
  year={2024},
  booktitle={ICML}
}

@inproceedings{rocamonde2023vlmrm,
  title={Vision-Language Models are Zero-Shot Reward Models for Reinforcement Learning},
  author={Rocamonde, Juan and Montesinos, Victoriano and Nava, Elvis and Perez, Ethan and Lindner, David},
  year={2024},
  booktitle={ICLR}
}

@article{lee2026roboreward,
  title={{RoboReward}: General-Purpose Vision-Language Reward Models for Robotics},
  author={Lee, Tony and Wagenmaker, Andrew and Pertsch, Karl and Liang, Percy and Levine, Sergey and Finn, Chelsea},
  journal={arXiv preprint arXiv:2601.00675},
  year={2026}
}

@inproceedings{zhang2025rewind,
  title={{ReWiND}: Language-Guided Rewards Teach Robot Policies without New Demonstrations},
  author={Zhang, Jiahui and Luo, Yusen and Anwar, Abrar and Sontakke, Sumedh and Lim, Joseph and Thomason, Jesse and Biyik, Erdem and Zhang, Jesse},
  year={2025},
  booktitle={CoRL}
}

@article{alakuijala2025vlc,
  title={Video-Language Critic: Transferable Reward Functions for Language-Conditioned Robotics},
  author={Alakuijala, Minttu and McLean, Reginald and Woungang, Isaac and Farsad, Nariman and Kaski, Samuel and Marttinen, Pekka and Yuan, Kai},
  journal={TMLR},
  year={2025}
}

@inproceedings{ma2025gvl,
  title={Vision Language Models are In-Context Value Learners},
  author={Ma, Yecheng Jason and Hejna, Joey and Fu, Chuyuan and Shah, Dhruv and Liang, Jacky and Xu, Zhuo and Kirmani, Sean and Xu, Peng and Driess, Danny and Xiao, Ted and Bastani, Osbert and Jayaraman, Dinesh and Yu, Wenhao and Zhang, Tingnan and Sadigh, Dorsa and Xia, Fei},
  year={2025},
  booktitle={ICLR}
}

@article{chen2026topreward,
  title={{TOPReward}: Token Probabilities as Hidden Zero-Shot Rewards for Robotics},
  author={Chen, Shirui and Harrison, Cole and Lee, Ying-Chun and Yang, Angela Jin and Ren, Zhongzheng and Ratliff, Lillian and Duan, Jiafei and Fox, Dieter and Krishna, Ranjay},
  journal={arXiv preprint arXiv:2602.19313},
  year={2026}
}

@inproceedings{liang2026robometer,
  title={Robometer: Scaling General-Purpose Robotic Reward Models via Trajectory Comparisons},
  author={Liang, Anthony and Korkmaz, Yigit and Zhang, Jiahui and Hwang, Minyoung and Anwar, Abrar and Kaushik, Sidhant and Shah, Aditya and Huang, Alex and Zettlemoyer, Luke and Fox, Dieter and Xiang, Yu and Li, Anqi and Bobu, Andreea and Gupta, Abhishek and Tu, Stephen and Biyik, Erdem and Zhang, Jesse},
  year={2026},
  booktitle={RSS}
}

@inproceedings{tan2025robodopamine,
  title={General Process Reward Modeling for Robotic Reinforcement Learning},
  author={Tan, Huajie and Chen, Sixiang and Xu, Yijie and Wang, Zixiao and Chi, Cheng and Ji, Yuheng and Lyu, Yaoxu and Zhao, Zhongxia and Chen, Xiansheng and Co, Peterson and Xie, Shaoxuan and Yao, Guocai and Wang, Pengwei and Wang, Zhongyuan and Zhang, Shanghang},
  year={2026},
  booktitle={CVPR}
}

@article{zhai2025vlac,
  title={A Vision-Language-Action-Critic Model for Robotic Real-World Reinforcement Learning},
  author={Zhai, Shaopeng and Zhang, Qi and Zhang, Tianyi and Huang, Fuxian and Zhang, Haoran and Zhou, Ming and Zhang, Shengzhe and Liu, Litao and Lin, Sixu and Pang, Jiangmiao},
  journal={arXiv preprint arXiv:2509.15937},
  year={2025}
}

@article{wu2026lrm,
  title={Large Reward Models: Generalizable Online Robot Reward Generation with Vision-Language Models},
  author={Wu, Yanru and Yuan, Weiduo and Qi, Ang and Guizilini, Vitor and Mao, Jiageng and Wang, Yue},
  journal={arXiv preprint arXiv:2603.16065},
  year={2026}
}

@article{lu2025vlarl,
  title={{VLA-RL}: Towards Masterful and General Robotic Manipulation with Scalable Reinforcement Learning},
  author={Lu, Guanxing and Guo, Wenkai and Zhang, Chubin and Zhou, Yuheng and Jiang, Haonan and Gao, Zifeng and Tang, Yansong and Wang, Ziwei},
  journal={arXiv preprint arXiv:2505.18719},
  year={2025}
}

@article{physicalintelligence2025pi06,
  title={{$\pi^{*}_{0.6}$}: a {VLA} That Learns From Experience},
  author={{Physical Intelligence} and others},
  journal={arXiv preprint arXiv:2511.14759},
  year={2025}
}

@inproceedings{ghasemipour2025selfimproving,
  title={Self-Improving Embodied Foundation Models},
  author={Ghasemipour, Seyed Kamyar Seyed and Wahid, Ayzaan and Tompson, Jonathan and Sanketi, Pannag and Mordatch, Igor},
  year={2025},
  booktitle={NeurIPS}
}

@inproceedings{mu2024drs,
  title={{DrS}: Learning Reusable Dense Rewards for Multi-Stage Tasks},
  author={Mu, Tongzhou and Liu, Minghua and Su, Hao},
  year={2024},
  booktitle={ICLR}
}

@inproceedings{kim2025reds,
  title={Subtask-Aware Visual Reward Learning from Segmented Demonstrations},
  author={Kim, Changyeon and Heo, Minho and Lee, Doohyun and Lee, Honglak and Shin, Jinwoo and Lim, Joseph J. and Lee, Kimin},
  year={2025},
  booktitle={ICLR}
}

@inproceedings{hung2025victor,
  title={{VICtoR}: Learning Hierarchical Vision-Instruction Correlation Rewards for Long-horizon Manipulation},
  author={Hung, Kuo-Han and Lo, Pang-Chi and Yeh, Jia-Fong and Hsu, Han-Yuan and Chen, Yi-Ting and Hsu, Winston},
  year={2025},
  booktitle={ICLR}
}

@inproceedings{chen2025sarm,
  title={{SARM}: Stage-Aware Reward Modeling for Long Horizon Robot Manipulation},
  author={Chen, Qianzhong and Yu, Justin and Schwager, Mac and Abbeel, Pieter and Shentu, Fred and Wu, Philipp},
  year={2026},
  booktitle={ICLR}
}

@article{procvlm2026,
  title={{ProcVLM}: Learning Procedure-Grounded Progress Rewards for Robotic Manipulation},
  author={Feng, Youhe and Shi, Hansen and Li, Haoyang and Guo, Xinlei and Wang, Yang and Zhang, Chengyang and Zhang, Jinkai and Zhang, Xiaohan and Tang, Jie and Zhang, Jing},
  journal={arXiv preprint arXiv:2605.08774},
  year={2026}
}

@inproceedings{yzhang2026progresslm,
  title={{PROGRESSLM}: Towards Progress Reasoning in Vision-Language Models},
  author={Zhang, Jianshu and Qian, Chengxuan and Sun, Haosen and Lu, Haoran and Wang, Dingcheng and Xue, Letian and Liu, Han},
  year={2026},
  booktitle={ACL}
}

@inproceedings{patel2025iker,
  title={A Real-to-Sim-to-Real Approach to Robotic Manipulation with {VLM}-Generated Iterative Keypoint Rewards},
  author={Patel, Shivansh and Yin, Xinchen and Huang, Wenlong and Garg, Shubham and Nayyeri, Hooshang and Fei-Fei, Li and Lazebnik, Svetlana and Li, Yunzhu},
  year={2025},
  booktitle={ICRA}
}

@inproceedings{
  mandikal2026sparta,
  title={Mash, Spread, Slice! Learning to Manipulate Object States via Visual Spatial Progress},
  author={Priyanka Mandikal and Jiaheng Hu and Shivin Dass and Sagnik Majumder and Roberto Mart{\'\i}n-Mart{\'\i}n and Kristen Grauman},
  booktitle={ICRA},
  year={2026},
}

@inproceedings{
  lee2025kagi,
  author={Lee, Olivia Y. and Xie, Annie and Fang, Kuan and Pertsch, Karl and Finn, Chelsea},
  booktitle={IROS}, 
  title={Affordance-Guided Reinforcement Learning via Visual Prompting}, 
  year={2025},
}

@inproceedings{
  guzey2025hudor,
  author={Guzey, Irmak and Dai, Yinlong and Savva, Georgy and Bhirangi, Raunaq and Pinto, Lerrel},
  booktitle={ICRA}, 
  title={Bridging the Human to Robot Dexterity Gap Through Object-Oriented Rewards}, 
  year={2025},
}

@inproceedings{shi2025p2r,
  title={{Points2Reward}: Robotic Manipulation Rewards from Just One Video},
  author={Shi, Junyao and Smith, Joshua and Qian, Jianing and Jayaraman, Dinesh},
  booktitle={RSS Workshop},
  year={2025}
}

@inproceedings{zhao2025training,
  title={Training-free Generation of Temporally Consistent Rewards from {VLMs}},
  author={Zhao, Yinuo and Yuan, Jiale and Xu, Zhiyuan and Hao, Xiaoshuai and Zhang, Xinyi and Wu, Kun and Che, Zhengping and Liu, Chi Harold and Tang, Jian},
  booktitle={ICCV},
  year={2025}
}

@inproceedings{
memmel2026closing,
title={Closing The Performance Gap Between Zero-shot And Post-trained Reward Models},
author={Marius Memmel and Ankit Goyal and Dieter Fox and Abhishek Gupta and Anqi Li and Fabio Ramos},
booktitle={Workshop: From Data to Decisions: VLA Pipelines for Real Robots, ICRA},
year={2026}
}

@inproceedings{pacaud2027guardian,
      title={Guardian: Detecting robotic manipulation failures with vision-language models},
      author={Paul Pacaud and Ricardo Garcia Pinel and Shizhe Chen and Cordelia Schmid},
      year={2027},
      booktitle={WACV}
}

@inproceedings{zeng2025diagnose,
  title={Diagnose, Correct, and Learn from Manipulation Failures via Visual Symbols},
  author={Zeng, Xianchao and Zhou, Xinyu and Li, Youcheng and Shi, Jiayou and Li, Tianle and Chen, Liangming and Ren, Lei and Li, Yong-Lu},
  booktitle={CVPR},
  year={2026}
}

@article{black2024pi_0,
  title={$\pi_0$: A Vision-Language-Action Flow Model for General Robot Control},
  author={Black, Kevin and Brown, Noah and Driess, Danny and Esmail, Adnan and Equi, Michael and Finn, Chelsea and Fusai, Niccolo and Groom, Lachy and Hausman, Karol and Ichter, Brian and others},
  journal={arXiv preprint arXiv:2410.24164},
  year={2024}
}

@inproceedings{wagenmaker2025steering,
  author    = {Wagenmaker, Andrew and Zhang, Yunchu and Nakamoto, Mitsuhiko and Park, Seohong and Yagoub, Waleed and Nagabandi, Anusha and Gupta, Abhishek and Levine, Sergey},
  title     = {Steering Your Diffusion Policy with Latent Space Reinforcement Learning},
  booktitle = {CoRL},
  year      = {2025},
}

@article{liu2023libero,
  title={{LIBERO}: Benchmarking knowledge transfer for lifelong robot learning},
  author={Liu, Bo and Zhu, Yifeng and Gao, Chongkai and Feng, Yihao and Liu, Qiang and Zhu, Yuke and Stone, Peter},
  journal={NeurIPS},
  year={2023}
}

@inproceedings{bellemare2017distributionalperspectivereinforcementlearning,
      title={A Distributional Perspective on Reinforcement Learning}, 
      author={Marc G. Bellemare and Will Dabney and Rémi Munos},
      year={2017},
      booktitle={ICML}
}

@inproceedings{farebrother2024stopregressingtrainingvalue,
      title={Stop Regressing: Training Value Functions via Classification for Scalable Deep RL}, 
      author={Jesse Farebrother and Jordi Orbay and Quan Vuong and Adrien Ali Taïga and Yevgen Chebotar and Ted Xiao and Alex Irpan and Sergey Levine and Pablo Samuel Castro and Aleksandra Faust and Aviral Kumar and Rishabh Agarwal},
      year={2024},
      booktitle={ICML}
}

@article{james2020rlbench,
  title={Rlbench: The robot learning benchmark \& learning environment},
  author={James, Stephen and Ma, Zicong and Arrojo, David Rovick and Davison, Andrew J},
  journal={RAL},
  year={2020}
}

@inproceedings{carion2020detr,
      title={End-to-End Object Detection with Transformers}, 
      author={Nicolas Carion and Francisco Massa and Gabriel Synnaeve and Nicolas Usunier and Alexander Kirillov and Sergey Zagoruyko},
      year={2020},
      booktitle={ECCV}
}

@article{khazatsky2024droid,
  author={Alexander Khazatsky and Karl Pertsch and Suraj Nair and Ashwin Balakrishna and Sudeep Dasari and Siddharth Karamcheti and Soroush Nasiriany and Mohan Kumar Srirama and Lawrence Yunliang Chen and Kirsty Ellis and Peter David Fagan and Joey Hejna and Masha Itkina and Marion Lepert and Yecheng Jason Ma and Patrick Tree Miller and Jimmy Wu and Suneel Belkhale and Shivin Dass and Huy Ha and Arhan Jain and Abraham Lee and Youngwoon Lee and Marius Memmel and Sungjae Park and Ilija Radosavovic and Kaiyuan Wang and Albert Zhan and Kevin Black and Cheng Chi and Kyle Beltran Hatch and Shan Lin and Jingpei Lu and Jean Mercat and Abdul Rehman and Pannag R. Sanketi and Archit Sharma and Cody Simpson and Quan Vuong and Homer Rich Walke and Blake Wulfe and Ted Xiao and Jonathan Heewon Yang and Arefeh Yavary and Tony Z. Zhao and Christopher Agia and Rohan Baijal and Mateo Guaman Castro and Daphne Chen and Qiuyu Chen and Trinity Chung and Jaimyn Drake and Ethan Paul Foster},
  title={{DROID}: A Large-Scale In-The-Wild Robot Manipulation Dataset},
  year={2024},
  journal={RSS},
}

@inproceedings{
cadene2026lerobot,
title={LeRobot:  An Open-Source Library for End-to-End Robot Learning},
author={Remi Cadene and Simon Alibert and Francesco Capuano and Michel Aractingi and Adil Zouitine and Pepijn Kooijmans and Jade Choghari and Martino Russi and Caroline Pascal and Steven Palma and Dana Aubakirova and Mustafa Shukor and Jess Moss and Alexander Soare and Quentin Lhoest and Quentin Gallou{\'e}dec and Thomas Wolf},
booktitle={ICLR},
year={2026},
}

@article{huang2026rynnvalue,
  title   = {{RynnValue}: Scaling Robotic Value Foundation Models with Temporal Distance},
  author  = {Huang, Dongchi and Zhang, Hongyin and Hou, Bohan and Huang, Siteng and
             Su, Zhian and Guo, Hang and Lu, Tong and Tang, Jiahao and Yang, Jianfei and
             Wang, Donglin and Peng, Peixi and Chen, Mingxiu and Zhao, Deli and Li, Xin},
  journal = {arXiv preprint arXiv:2608.09853},
  year    = {2026},
}

@inproceedings{schroeder2026soler1,
  title         = {{SOLE-R1}: Video-Language Reasoning as the Sole Reward for On-Robot Reinforcement Learning},
  author        = {Schroeder, Philip and Weng, Thomas and Schmeckpeper, Karl and Rosen, Eric and Hart, Stephen and Biza, Ondrej},
    booktitle = {NeurIPS},
    year      = {2026}
}

@article{xu2026nimcritic,
  title   = {Predictive Long-Horizon Progress Modeling with Action-Aware Quantification},
  author  = {Xu, Tianchi and Zheng, Yalin and Zhu, Yangxin and Ren, Ruonan and Fu, Zheng and Wang, Yunlong and Zhong, Yuanxin},
  journal = {arXiv preprint arXiv:2610.32776},
  year    = {2026},
}

@inproceedings{robocasa365,
  title={{RoboCasa365}: A Large-Scale Simulation Framework for Training and Benchmarking Generalist Robots},
  author={Soroush Nasiriany and Sepehr Nasiriany and Abhiram Maddukuri and Yuke Zhu},
  booktitle={ICLR},
  year={2026}
}

@inproceedings{yang2026robolab,
    author    = {Xuning Yang and Rishit Dagli and Alex Zook and Hugo Hadfield and Ankit Goyal and Stan Birchfield and Fabio Ramos and Jonathan Tremblay},
    title     = {{RoboLab: A High-Fidelity Simulation Benchmark for Analysis of Task Generalist Policies}},
    booktitle = {RSS},
    year      = {2026},
}

@misc{zhang2024vlabench,
    title={VLABench: A Large-Scale Benchmark for Language-Conditioned Robotics Manipulation with Long-Horizon Reasoning Tasks}, 
    author={Shiduo Zhang and Zhe Xu and Peiju Liu and Xiaopeng Yu and Yuan Li and Qinghui Gao and Zhaoye Fei and Zhangyue Yin and Zuxuan Wu and Yu-Gang Jiang and Xipeng Qiu},
    year={2024},
}

@article{taomaniskill3,
  title={ManiSkill3: GPU Parallelized Robotics Simulation and Rendering for Generalizable Embodied AI},
  author={Stone Tao and Fanbo Xiang and Arth Shukla and Yuzhe Qin and Xander Hinrichsen and Xiaodi Yuan and Chen Bao and Xinsong Lin and Yulin Liu and Tse-kai Chan and Yuan Gao and Xuanlin Li and Tongzhou Mu and Nan Xiao and Arnav Gurha and Viswesh Nagaswamy Rajesh and Yong Woo Choi and Yen-Ru Chen and Zhiao Huang and Roberto Calandra and Rui Chen and Shan Luo and Hao Su},
  journal = {Robotics: Science and Systems},
  year={2025},
}

@inproceedings{mandlekar2023mimicgen,
    title={MimicGen: A Data Generation System for Scalable Robot Learning using Human Demonstrations},
    author={Mandlekar, Ajay and Nasiriany, Soroush and Wen, Bowen and Akinola, Iretiayo and Narang, Yashraj and Fan, Linxi and Zhu, Yuke and Fox, Dieter},
    booktitle={7th Annual Conference on Robot Learning},
    year={2023}
}

@misc{jain2025polarisscalablerealtosimevaluations,
      title={PolaRiS: Scalable Real-to-Sim Evaluations for Generalist Robot Policies}, 
      author={Arhan Jain and Mingtong Zhang and Kanav Arora and William Chen and Marcel Torne and Muhammad Zubair Irshad and Sergey Zakharov and Yue Wang and Sergey Levine and Chelsea Finn and Wei-Chiu Ma and Dhruv Shah and Abhishek Gupta and Karl Pertsch},
      year={2025},
      journal = {arXiv preprint arXiv:2512.16881},
}

@misc{ruan2026x2realextensivesimulationbenchmark,
  title={X2Real: an eXtensive simulation benchmark for real-world generalist policies}, 
  author={Lian Ruan and Jade Yang and Sherphylan Gao and Felix Gao and Kyson Liang and Galen Liu and Ligo Wu and Lane Jin and Guu Gu and Bevan Xie and Cloud Yan and Zongzi Yuan and Kino Luo and Emma Chen and Shuwen Chen and Yang Ping and Miles Guo and Rain Sun and Kayden Zhang and Alex Du and Ruihai Wu and Liang Hao and Zhaoshuo Li and Roy Gan and Hao Wang and Qian Wang},
  year={2026},
  journal = {arXiv preprint arXiv:2609.27449},
}

@article{chen2026robodojo,
  title={{RoboDojo}: A Unified Sim-and-Real Benchmark for Comprehensive Evaluation of Generalist Robot Manipulation Policies},
  author={Chen, Tianxing and Chen, Yue and Li, Zixuan and Tang, Junyuan and Su, Kailun and Wan, Weijie and Chen, Baijun and Lu, Haoran and Yan, Haowen and Su, Honghao and others},
  journal={arXiv preprint arXiv:2607.04434},
  year={2026}
}

@InProceedings{robotwin2025cvpr,
  author = {Mu, Yao and Chen, Tianxing and Chen, Zanxin and Peng, Shijia and Lan, Zhiqian and Gao, Zeyu and Liang, Zhixuan and Yu, Qiaojun and Zou, Yude and Xu, Mingkun and Lin, Lunkai and Xie, Zhiqiang and Ding, Mingyu and Luo, Ping},
  title = {RoboTwin: Dual-Arm Robot Benchmark with Generative Digital Twins},
  booktitle = {CVPR},
  year = {2025},
}

@article{abc2026,
  title         = {Scalable Behavior Cloning with Open Data, Training, and Evaluation},
  author        = {Arthur Allshire and Himanshu Gaurav Singh and Ritvik Singh and Adam Rashid and Hongsuk Choi and David McAllister and Justin Yu and Yiyuan Chen and Huang Huang and Pieter Abbeel and Xi Chen and Rocky Duan and Phillip Isola and Jitendra Malik and Fred Shentu and Guanya Shi and Philipp Wu and Angjoo Kanazawa},
  year          = {2026},
journal={arXiv preprint arXiv:2606.27375},
}

@article{hickok2026so101benchaccessiblespatial,
      title={SO-101 Bench: Accessible Spatial Manipulation}, 
      author={Truman Hickok},
      journal={arXiv preprint arXiv:2610.36420},
      year={2026},
}

@article{li24simpler,
         title={Evaluating Real-World Robot Manipulation Policies in Simulation},
         author={Xuanlin Li and Kyle Hsu and Jiayuan Gu and Karl Pertsch and Oier Mees and Homer Rich Walke and Chuyuan Fu and Ishikaa Lunawat and Isabel Sieh and Sean Kirmani and Sergey Levine and Jiajun Wu and Chelsea Finn and Hao Su and Quan Vuong and Ted Xiao},
         journal = {arXiv preprint arXiv:2405.05941},
         year={2024}
}

@article{marrie2026reki,
  title   = {{REKI}: Registering Knowledge in {VLAs}},
  author  = {Marrie, Juliette and Pacaud, Paul and Ramanana Rahary, Adrien and Chen, Shizhe and B{\"o}hle, Moritz},
  journal = {arXiv:2610.22178},
  year    = {2026}
}

@inproceedings{kim2026cosmos,
  title={Cosmos Policy: Fine-Tuning Video Models for Visuomotor Control and Planning},
  author={Kim, Moo Jin and Gao, Yihuai and Lin, Tsung-Yi and Lin, Yen-Chen and Ge, Yunhao and Lam, Grace and Liang, Percy and Song, Shuran and Liu, Ming-Yu and Finn, Chelsea and Gu, Jinwei},
  booktitle={ICLR},
  year={2026}
}

@InProceedings{zheng2025xvla,
  title   = {{X-VLA}: Soft-Prompted Transformer as Scalable Cross-Embodiment Vision-Language-Action Model},
  author  = {Zheng, Jinliang and Li, Jianxiong and Wang, Zhihao and Liu, Dongxiu and Kang, Xirui
             and Feng, Yuchun and Zheng, Yinan and Zou, Jiayin and Chen, Yilun and Zeng, Jia and others},
  booktitle = {ICLR},
  year    = {2026}
}

@inproceedings{intelligence2025pi05,
      title={$\pi_{0.5}$: a Vision-Language-Action Model with Open-World Generalization}, 
      author={Physical Intelligence and Kevin Black and Noah Brown and James Darpinian and Karan Dhabalia and Danny Driess and Adnan Esmail and Michael Equi and Chelsea Finn and Niccolo Fusai and Manuel Y. Galliker and Dibya Ghosh and Lachy Groom and Karol Hausman and Brian Ichter and Szymon Jakubczak and Tim Jones and Liyiming Ke and Devin LeBlanc and Sergey Levine and Adrian Li-Bell and Mohith Mothukuri and Suraj Nair and Karl Pertsch and Allen Z. Ren and Lucy Xiaoyang Shi and Laura Smith and Jost Tobias Springenberg and Kyle Stachowicz and James Tanner and Quan Vuong and Homer Walke and Anna Walling and Haohuan Wang and Lili Yu and Ury Zhilinsky},
      year={2025},
      booktitle={CoRL},
}

@article{sedlacek2025realm,
    title={{REALM}: A Real-to-Sim Validated Benchmark for Generalization in Robotic Manipulation},
    author={Martin Sedlacek and Pavlo Yefanov and Georgy Ponimatkin and Jai Bardhan and
            Simon Pilc and Mederic Fourmy and Evangelos Kazakos and Cees G. M. Snoek and
            Josef Sivic and Vladimir Petrik},
    journal={IEEE Robotics and Automation Letters (RA-L)},
    year={2026}
}

@inproceedings{carion2025sam3segmentconcepts,
      title={{SAM} 3: Segment Anything with Concepts},
      author={Nicolas Carion and Laura Gustafson and Yuan-Ting Hu and Shoubhik Debnath and Ronghang Hu and Didac Suris and Chaitanya Ryali and Kalyan Vasudev Alwala and Haitham Khedr and Andrew Huang and Jie Lei and Tengyu Ma and Baishan Guo and Arpit Kalla and Markus Marks and Joseph Greer and Meng Wang and Peize Sun and Roman Rädle and Triantafyllos Afouras and Effrosyni Mavroudi and Katherine Xu and Tsung-Han Wu and Yu Zhou and Liliane Momeni and Rishi Hazra and Shuangrui Ding and Sagar Vaze and Francois Porcher and Feng Li and Siyuan Li and Aishwarya Kamath and Ho Kei Cheng and Piotr Dollár and Nikhila Ravi and Kate Saenko and Pengchuan Zhang and Christoph Feichtenhofer},
      year={2026},
      booktitle={ICLR},
}

@InProceedings{Mei_2026_CVPR_RobotSeg,
    author    = {Mei, Haiyang and Huang, Qiming and Ci, Hai and Shou, Mike Zheng},
    title     = {{RobotSeg}: A Model and Dataset for Segmenting Robots in Image and Video},
    booktitle = {Proceedings of the Computer Vision and Pattern Recognition Conference (CVPR)},
    month     = {June},
    year      = {2026},
}

@InProceedings{open_x_embodiment_rt_x_2023,
title={Open {X-E}mbodiment: Robotic Learning Datasets and {RT-X} Models},
author = {Open X-Embodiment Collaboration},
booktitle  = {ICRA},
year = {2024},
}

@article{zhai2026helphumanefficientlargescalerobot,
      title={{HELP}: Human-Efficient Large-Scale Robot Post-Training with Rollout Segmentation}, 
      author={Shaopeng Zhai and Qi Zhang and Tianyi Zhang and Haoran Zhang and Fuxian Huang and Zhanhui Lin and Zijun Xu and Weinan Zhang},
      year={2026},
      journal={arXiv preprint arXiv:2607.09776},
}

@article{gu2026safe,
  title={{SAFE}: Multitask failure detection for vision-language-action models},
  author={Gu, Qiao and Ju, Yuanliang and Sun, Shengxiang and Gilitschenski, Igor and Nishimura, Haruki and Itkina, Masha and Shkurti, Florian},
  journal={NeurIPS},
  year={2025}
}

@article{yang2025qwen3technicalreport,
      title={Qwen3 Technical Report}, 
      author={An Yang and Anfeng Li and Baosong Yang and Beichen Zhang and Binyuan Hui and Bo Zheng and Bowen Yu and Chang Gao and Chengen Huang and Chenxu Lv and Chujie Zheng and Dayiheng Liu and Fan Zhou and Fei Huang and Feng Hu and Hao Ge and Haoran Wei and Huan Lin and Jialong Tang and Jian Yang and Jianhong Tu and Jianwei Zhang and Jianxin Yang and Jiaxi Yang and Jing Zhou and Jingren Zhou and Junyang Lin and Kai Dang and Keqin Bao and Kexin Yang and Le Yu and Lianghao Deng and Mei Li and Mingfeng Xue and Mingze Li and Pei Zhang and Peng Wang and Qin Zhu and Rui Men and Ruize Gao and Shixuan Liu and Shuang Luo and Tianhao Li and Tianyi Tang and Wenbiao Yin and Xingzhang Ren and Xinyu Wang and Xinyu Zhang and Xuancheng Ren and Yang Fan and Yang Su and Yichang Zhang and Yinger Zhang and Yu Wan and Yuqiong Liu and Zekun Wang and Zeyu Cui and Zhenru Zhang and Zhipeng Zhou and Zihan Qiu},
      year={2025},
      journal={arXiv preprint arXiv:2505.09388},
}

@inproceedings{agia2024sentinel,
  title={Unpacking Failure Modes of Generative Policies: Runtime Monitoring of Consistency and Progress},
  author={Agia, Christopher and Sinha, Rohan and Yang, Jingyun and Cao, Zi-ang and Antonova, Rika and Pavone, Marco and Bohg, Jeannette},
  booktitle={CoRL},
  year={2024}
}

@inproceedings{rezatofighi2019generalizedintersectionunionmetric,
      title={Generalized Intersection over Union: A Metric and A Loss for Bounding Box Regression}, 
      author={Hamid Rezatofighi and Nathan Tsoi and JunYoung Gwak and Amir Sadeghian and Ian Reid and Silvio Savarese},
      booktitle={CVPR},
      year={2019},
}

@article{xu2026robodopamine20historyconditionedoodaware,
      title={{Robo-Dopamine} 2.0: History-Conditioned and {OOD}-Aware Process Reward Modeling for Robotic Manipulation}, 
      author={Yijie Xu and Haopeng Jin and Run Zhou and Shengbang Liu and Sixiang Chen and Hongyang Cheng and Sicheng Hu and Peterson Co and Jinwen Luo and Huajie Tan and Shanghang Zhang},
      year={2026},
      journal={arXiv preprint arXiv:2608.15680},
}

@inproceedings{wang2020minilmdeepselfattentiondistillation,
      title={{MiniLM}: Deep Self-Attention Distillation for Task-Agnostic Compression of Pre-Trained Transformers}, 
      author={Wenhui Wang and Furu Wei and Li Dong and Hangbo Bao and Nan Yang and Ming Zhou},
      year={2020},
      booktitle={NeurIPS},
}

@inproceedings{loshchilov2019decoupledweightdecayregularization,
      title={Decoupled Weight Decay Regularization}, 
      author={Ilya Loshchilov and Frank Hutter},
      year={2019},
      booktitle={ICLR},
}

@inproceedings{agarwal2022deepreinforcementlearningedge,
      title={Deep Reinforcement Learning at the Edge of the Statistical Precipice}, 
      author={Rishabh Agarwal and Max Schwarzer and Pablo Samuel Castro and Aaron Courville and Marc G. Bellemare},
      year={2021},
      booktitle={NeurIPS}
}

@inproceedings{walke2023bridgedata,
    title={BridgeData V2: A Dataset for Robot Learning at Scale},
    author={Walke, Homer and Black, Kevin and Lee, Abraham and Kim, Moo Jin and Du, Max and Zheng, Chongyi and Zhao, Tony and Hansen-Estruch, Philippe and Vuong, Quan and He, Andre and Myers, Vivek and Fang, Kuan and Finn, Chelsea and Levine, Sergey},
    booktitle={CoRL},
    year={2023}
}

@inproceedings{brohan2023rt1roboticstransformerrealworld,
      title={RT-1: Robotics Transformer for Real-World Control at Scale}, 
      author={Anthony Brohan and Noah Brown and Justice Carbajal and Yevgen Chebotar and Joseph Dabis and Chelsea Finn and Keerthana Gopalakrishnan and Karol Hausman and Alex Herzog and Jasmine Hsu and Julian Ibarz and Brian Ichter and Alex Irpan and Tomas Jackson and Sally Jesmonth and Nikhil J Joshi and Ryan Julian and Dmitry Kalashnikov and Yuheng Kuang and Isabel Leal and Kuang-Huei Lee and Sergey Levine and Yao Lu and Utsav Malla and Deeksha Manjunath and Igor Mordatch and Ofir Nachum and Carolina Parada and Jodilyn Peralta and Emily Perez and Karl Pertsch and Jornell Quiambao and Kanishka Rao and Michael Ryoo and Grecia Salazar and Pannag Sanketi and Kevin Sayed and Jaspiar Singh and Sumedh Sontakke and Austin Stone and Clayton Tan and Huong Tran and Vincent Vanhoucke and Steve Vega and Quan Vuong and Fei Xia and Ted Xiao and Peng Xu and Sichun Xu and Tianhe Yu and Brianna Zitkovich},
      year={2023},
      booktitle={RSS}
}

@article{contributors2026agibotworldcolosseolargescale,
      title={AgiBot World Colosseo: A Large-scale Manipulation Platform for Scalable and Intelligent Embodied Systems}, 
      author={AgiBot World Contributors and Qingwen Bu and Jisong Cai and Li Chen and Xiuqi Cui and Yan Ding and Siyuan Feng and Shenyuan Gao and Xindong He and Xuan Hu and Xu Huang and Shu Jiang and Yuxin Jiang and Cheng Jing and Hongyang Li and Jialu Li and Chiming Liu and Yi Liu and Yuxiang Lu and Jianlan Luo and Ping Luo and Yao Mu and Yuehan Niu and Yixuan Pan and Jiangmiao Pang and Yu Qiao and Guanghui Ren and Cheng Ruan and Jiaqi Shan and Yongjian Shen and Chengshi Shi and Mingkang Shi and Modi Shi and Chonghao Sima and Jianheng Song and Huijie Wang and Wenhao Wang and Dafeng Wei and Chengen Xie and Guo Xu and Junchi Yan and Cunbiao Yang and Lei Yang and Shukai Yang and Maoqing Yao and Jia Zeng and Chi Zhang and Qinglin Zhang and Bin Zhao and Chengyue Zhao and Jiaqi Zhao and Jianchao Zhu},
      year={2026},
      journal={arXiv preprint arXiv:2503.06669},
}

@article{galaxea2025,
    title={Galaxea G0: Open-World Dataset and Dual-System VLA Model},
    author={Galaxea Team},
    journal={arXiv preprint arXiv:2509.00576v1},
    year={2025}
}

@article{zhao2026humanoideverydaycomprehensiverobotic,
      title={Humanoid Everyday: A Comprehensive Robotic Dataset for Open-World Humanoid Manipulation}, 
      author={Zhenyu Zhao and Hongyi Jing and Xiawei Liu and Jiageng Mao and Abha Jha and Hanwen Yang and Rong Xue and Sergey Zakharov and Vitor Guizilini and Yue Wang},
      year={2026},
      journal={arXiv preprint arXiv:2510.08807},
}

@article{lee2025molmoactactionreasoningmodels,
      title={MolmoAct: Action Reasoning Models that can Reason in Space}, 
      author={Jason Lee and Jiafei Duan and Haoquan Fang and Yuquan Deng and Shuo Liu and Boyang Li and Bohan Fang and Jieyu Zhang and Yi Ru Wang and Sangho Lee and Winson Han and Wilbert Pumacay and Angelica Wu and Rose Hendrix and Karen Farley and Eli VanderBilt and Ali Farhadi and Dieter Fox and Ranjay Krishna},
      year={2025},
      journal={arXiv preprint arXiv:2508.07917},
}

@article{qiu2025humanoidpolicyhumanph2d,
      title={Humanoid Policy ~ Human Policy}, 
      author={Ri-Zhao Qiu and Shiqi Yang and Xuxin Cheng and Chaitanya Chawla and Jialong Li and Tairan He and Ge Yan and David J. Yoon and Ryan Hoque and Lars Paulsen and Ge Yang and Jian Zhang and Sha Yi and Guanya Shi and Xiaolong Wang},
      year={2025},
      journal={arXiv preprint arXiv:2503.13441},
}

@article{xie2025h2rhuman2robotlearningrobotactions,
      title={Human2Robot: Learning Robot Actions from Paired Human-Robot Videos}, 
      author={Sicheng Xie and Haidong Cao and Zejia Weng and Zhen Xing and Haoran Chen and Shiwei Shen and Jiaqi Leng and Zuxuan Wu and Yu-Gang Jiang},
      year={2025},
      journal={arXiv preprint arXiv:2502.16587},
}

@inproceedings{
  fang2024rh20t,
  title        = {RH20T: A Comprehensive Robotic Dataset for Learning Diverse Skills in One-Shot},
  author       = {Fang, Hao-Shu and Fang, Hongjie and Tang, Zhenyu and Liu, Jirong and Wang, Chenxi and Wang, Junbo and Zhu, Haoyi and Lu, Cewu},
  booktitle    = {ICRA},
  year         = {2024},
}

@inproceedings{atreya2025roboarena,
  title = {RoboArena: Distributed Real-World Evaluation of Generalist Robot Policies},
  author = {Atreya, Pranav and Pertsch, Karl and Lee, Tony and Kim, Moo Jin and Jain, Arhan and Kuramshin, Artur and Eppner, Clemens and Neary, Cyrus and Hu, Edward and Ramos, Fabio and others},
  booktitle = {CoRL},
  year = {2025}
}

@inproceedings{soarzhou2024autonomous,
    title={Autonomous Improvement of Instruction Following Skills via Foundation Models},
    author={Zhiyuan Zhou and Pranav Atreya and Abraham Lee and Homer Walke and Oier Mees and Sergey Levine},
    booktitle = {CoRL},
    year={2024},
}

@inproceedings{zhou2025autoeval,
    title={AutoEval: Autonomous Evaluation of Generalist Robot Manipulation Policies in the Real World},
    author={Zhou, Zhiyuan and Atreya, Pranav and Tan, You Liang and Pertsch, Karl and Levine, Sergey},
    booktitle = {CoRL},
    year={2025},
}

@inproceedings{inceoglu2020finonet,
  title={FINO-Net: A Deep Multimodal Sensor Fusion Framework for Manipulation Failure Detection},
  author={Inceoglu, Arda and Aksoy, Eren Erdal and Ak, Abdullah Cihan and Sariel, Sanem},
  booktitle={IROS},
  year={2021},
}
